\documentclass[10pt,twocolumn,letterpaper]{article}

\PassOptionsToPackage{table}{xcolor}
\usepackage[pagenumbers]{cvpr} %

\usepackage{multirow}
\usepackage{graphicx}

\definecolor{cvprblue}{rgb}{0.21,0.49,0.74}
\usepackage[pagebackref,breaklinks,colorlinks,allcolors=cvprblue]{hyperref}

\def\confName{CVPR}
\def\confYear{2027}

\title{WAX: Grounding World-Action Representation for Cross-Embodiment\\ Robot Learning}

\author{
\textbf{
Zhihao Sun$^{1\star}$\quad
Xinjiang Wang$^{2\star}$\quad
Yujian Hu$^{1}$\quad
Liu Liu$^{2\dagger}$\quad
Yuhan Guo$^{3}$\quad
Haoyi Jiang$^{4}$
}
\\
\textbf{
Xia Chen$^{2}$\quad
Taojun Ding$^{2}$\quad
Zhizhong Su$^{2}$\quad
Yu-Gang Jiang$^{1}$\quad
Zuxuan Wu$^{1}$
}\\[3pt]
$^{1}$Institute of Trustworthy Embodied AI, Fudan University\quad
$^{2}$Horizon Robotics\\
$^{3}$Shanghai Jiao Tong University\quad
$^{4}$Huazhong University of Science \& Technology\\[2pt]
{\normalsize $^{\star}$Equal Contribution \quad $^{\dagger}$Project Leader}\\[2pt]
{\hypersetup{urlcolor=magenta}\href{https://sunzhihao18.github.io/WAX}{https://sunzhihao18.github.io/WAX}}
}

\begin{document}

\twocolumn[{
    \renewcommand\twocolumn[1][]{#1}
    \maketitle
    \begin{center}
    \centering
    \includegraphics[width=\linewidth]{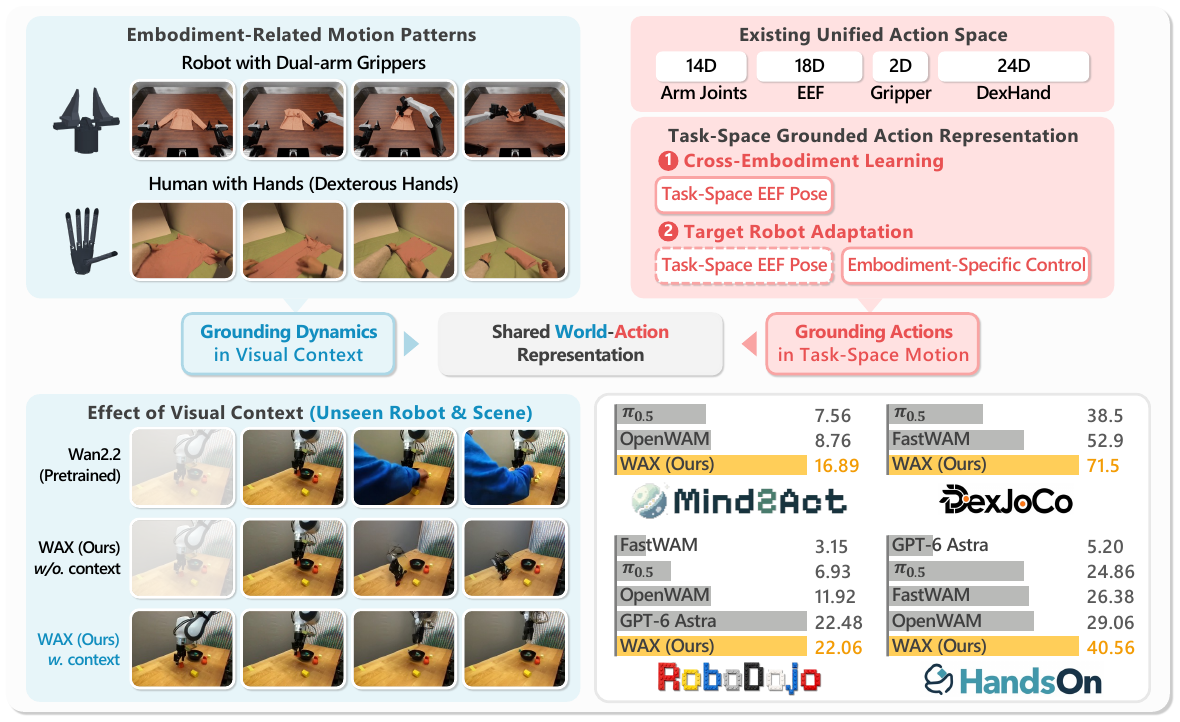}
    \captionof{figure}{\textbf{Grounding world-action representations across embodiments.} Visual observations of humans and robots reveal embodiment-related motion patterns, providing context for shared dynamics learning. For actions, WAX first learns shared task-space motion and then incorporates embodiment-specific controls during adaptation. Together, these designs support learning shared world-action representations. The video predictions illustrate the effect of visual context on an unseen robot and scene, while evaluations on Mind2Act, RoboDojo, DexJoCo, and HandsOn demonstrate the effectiveness across gripper and dexterous-hand manipulation.}
    \label{figure:teaser}
    \end{center}
    \vspace{8mm}
}]

\begin{abstract}

Cross-embodiment learning enables robot models to benefit from a broader range of manipulation experience from humans and diverse robots. However, differences in action spaces and motion patterns make it challenging to learn shared representations across embodiments. Grounding shared world-action representations therefore requires establishing comparable motion semantics while accounting for embodiment-related differences in visual dynamics. We present \textbf{WAX}, a world-action model that grounds shared action representations in task-space motion and dynamics learning in visual context.
For action grounding, a staged training procedure first learns shared end-effector motion from human and robot data, then introduces embodiment-specific joint supervision during adaptation while retaining task-space supervision. For dynamics grounding, a compact visual context representation conditions future video prediction on motion trends and embodiment-related motion patterns. Directed video-to-action attention further makes predicted future features available for action generation.
We train WAX on about 10,000 hours of human data and only 250 hours of robot data. Evaluations on diverse benchmarks demonstrate its effectiveness across gripper and dexterous-hand manipulation. Comprehensive ablations demonstrate the benefits of grounding dynamics learning in visual context and action representations in shared task-space motion, and validate the staged training design.

\end{abstract}

\section{Introduction}
\label{sec:intro}

Building generalist manipulation models across robot embodiments and tasks requires diverse manipulation experience~\cite{o2024open,intelligence2025pi_,team2024octo,kim2024openvla,black2024pi_0}. Human, gripper-robot, and dexterous-hand data offer complementary strengths in scale, task coverage, and manipulation capabilities. Combining these sources can broaden the experience available to each embodiment~\cite{wang2024dexcap,kareer2025egomimic,sun2026ego4wam,wang2023mimicplay,fu2024humanplus}. However, differences in embodiment and control signals complicate joint learning. Effective cross-embodiment learning must identify what can be shared while retaining the information needed for embodiment-specific control~\cite{bousmalis2023robocat}.

World-action models jointly predict future video frames and actions, allowing predictions about how a scene will evolve to inform action generation~\cite{zhu2025unified,ye2026world,wang2026openwam,cheang2024gr,shen2026videovla}. This provides a basis for learning from visual experience and action supervision across human and robot embodiments. However, action signals can have different physical meanings across embodiments, and visual observations reveal embodiment-related motion patterns. Grounding a shared world-action representation, therefore, requires establishing comparable motion semantics while accounting for embodiment-related differences in visual dynamics~\cite{ICLR2024_2c37c5bc,hu2024video}.

Comparable end-effector (EEF) motions can require substantially different joint commands across embodiments. Organizing heterogeneous actions into a unified action representation enables joint training, but the physical meaning of joint commands remains embodiment-dependent~\cite{yuan2026qwen,sun2026ego4wam,wang2026openwam,liu2025rdt}. Under consistent coordinate conventions, EEF motion provides a comparable task-space description across embodiments, offering a common physical basis for shared action learning~\cite{kareer2025egomimic,yuan2026qwen,chi2024universal}. However, task-space motion alone cannot fully specify embodiment-specific controls, particularly the joint coordination required for dexterous manipulation. This motivates grounding shared action representations in EEF motion, first learning common motion from human and robot data and then adapting to embodiment-specific control spaces.

Learning shared visual dynamics across embodiments requires accounting for differences in motion and the resulting changes in the scene. The current observation shows the state of the embodiment and the scene, while a sequence of observations reveals motion direction and embodiment-related motion patterns. This visual context grounds future prediction in the observed motion of each embodiment~\cite{yuan2026qwen,liu2026cswam,li2024vision}. We hypothesize that it helps a shared world model account for embodiment differences while learning transferable dynamics from human and robot data.

We introduce WAX, a world-action model that learns shared representations across embodiments by grounding visual dynamics in temporal context and action learning in shared task-space motion. WAX uses a compact visual context representation to condition future video prediction on motion trends and embodiment-related motion patterns. Directed video-to-action attention allows the action branch to use predicted future visual features during action generation. Training proceeds in three stages. We first pre-train the world branch on human and robot manipulation videos through context-conditioned future prediction. We then jointly train the world and action branches to predict future video frames and EEF motion, using shared EEF encoders and decoders to learn common task-space representations across embodiments. During target-robot adaptation, we retain EEF supervision and introduce embodiment-specific mappings for joint commands, allowing the shared representation to support the controls required by each robot. We train WAX on about 10,000 hours of human manipulation data and only 250 hours of robot data, then adapt a common pretrained checkpoint to Mind2Act, RoboDojo, DexJoCo, and HandsOn to evaluate its effectiveness across gripper and dexterous-hand manipulation. Our main contributions are summarized as follows:
\begin{itemize}[leftmargin=*]
    \item We introduce WAX, which grounds world-action representations across embodiments to support joint learning from human data and diverse robot embodiments.
    
    \item We design a staged action-learning framework that grounds shared action representations in task-space motion and adapts them to embodiment-specific control.
    
    \item We incorporate visual context to ground shared dynamics learning across embodiments and condition action generation on predicted future features.

    \item We train WAX on about 10,000 hours of human data and only 250 hours of robot data. Evaluations on diverse benchmarks demonstrate its effectiveness across gripper and dexterous-hand manipulation.
\end{itemize}

\section{Related Work}
\label{sec:related_work}

\vspace{0.05in}
\noindent \textbf{World-Action Models.}
Future visual prediction connects manipulation experience in videos with robot control, serving as a basis for visual planning and policy learning~\cite{NEURIPS2023_1d5b9233,ICLR2024_2c37c5bc,sun2026handworld}.
Jointly modeling future video and actions further couples visual dynamics with executable control~\cite{zhu2025unified,ye2026world}.
Recent studies examine how video supervision, world-action information flow, and human-robot data composition affect the resulting policies~\cite{yuan2026fast,wang2026openwam,sun2026ego4wam}.
Execution histories support in-context policy adaptation, while semantic visual histories provide both video and action branches with temporal context for robustness under visual distribution shifts~\cite{yuan2026qwen,liu2026cswam}.
Our focus is \emph{grounding shared dynamics learning in visual context}, using motion trends and embodiment-related motion patterns to support learning transferable dynamics across embodiments. Directed video-to-action attention makes predicted future features available for action generation.

\vspace{0.05in}
\noindent \textbf{Cross-Embodiment Learning.}
Training shared policies on diverse robot data expands the manipulation experience available beyond any single embodiment~\cite{o2024open,doshi2024scaling,intelligence2025pi_}.
Human demonstrations further extend this experience through motion retargeting, human-to-robot trajectory synthesis, and joint policy training~\cite{wang2024dexcap,yuan2026qwen,kareer2025egomimic}.
A central modeling choice is how to connect actions across embodiments.
Unified action representations place end-effector motion, joint controls, and gripper commands in predefined slots, while embodiment-specific interfaces or learned conditioning accommodate heterogeneous control spaces~\cite{yuan2026qwen,sun2026ego4wam,wang2026openwam,wang2024scaling,zheng2026x}.
These designs enable shared policy training, while the physical meaning of joint commands remains embodiment-dependent.
Consistent task-space conventions provide a basis for sharing motion across embodiments~\cite{kareer2025egomimic,yuan2026qwen}. Pose-space prediction has also been combined with joint-space control to learn from human and robot demonstrations~\cite{kareer2025egomimic}.
Building on these ideas, WAX focuses on grounding shared action representations in task-space motion through staged world-action learning.
Shared end-effector encoders and decoders provide a common parameterization for task-space motion, while embodiment-specific mappings support arm joint commands and gripper or hand control during adaptation.

\section{Method}
\label{sec:method}

WAX learns shared dynamics and action representations from human and robot manipulation data.
The central challenge is to learn common motion semantics while accounting for embodiment-related differences in visual dynamics.
WAX grounds shared dynamics learning in visual context and action representations in task-space motion. Visual context provides motion trends and embodiment-related motion patterns, while shared end-effector motion provides comparable action semantics across embodiments.

\subsection{Problem Formulation}
\label{sec:problem_formulation}

Let $e$ denote an embodiment and $\ell$ a task instruction.
At time $t$, the model observes a current multi-view image $o_t$, a sequence of history observations $\mathcal{H}_t$ providing visual context, and an embodiment state $s_t^e$.
We jointly model a future visual sequence $V_t$ and an action chunk $A_t^e$:
\begin{equation}
    p_\theta(V_t, A_t^e \mid o_t, \mathcal{H}_t, s_t^e, \ell, e).
\end{equation}
Future video frames describe how the scene evolves, and actions specify motion and control in an embodiment-dependent space.
Our goal is to learn from both forms of supervision across embodiments and adapt the resulting model to each robot's control requirements.
Human motion annotations and robot control targets provide action supervision according to the fields available in each dataset.

\begin{figure}[t]
\centering
\includegraphics[width=\linewidth]{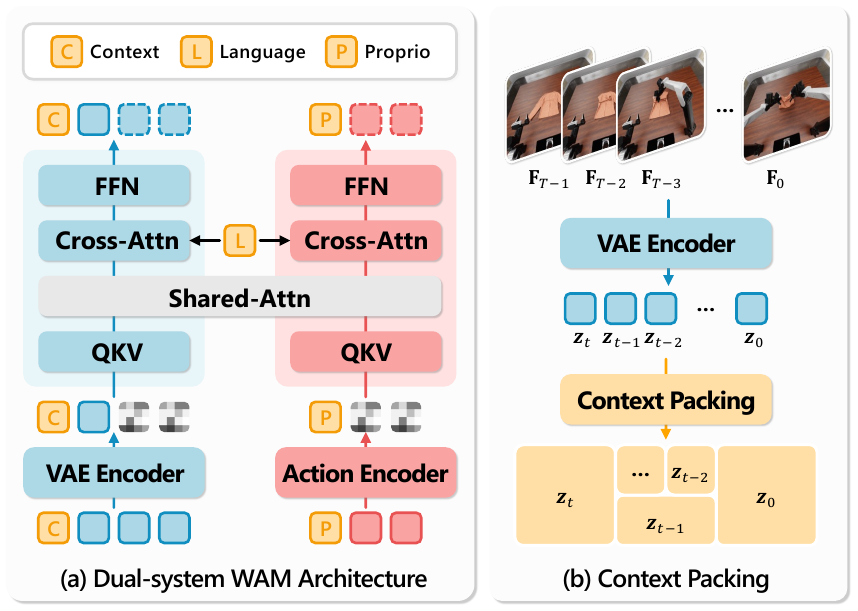}
\caption{\textbf{WAX architecture and visual context packing.} (a) The dual-branch model jointly predicts future video frames and actions, using compact visual context and directed video-to-action attention. (b) Multi-scale context packing preserves temporal context within a limited token budget.}
\vspace{-1em}
\label{fig:method}
\end{figure}

\vspace{0.05in}
\noindent \textbf{Overview.}
WAX consists of a video branch initialized from Wan2.2~\cite{wan2025wan} and an action branch shared across embodiments, as shown in Figure~\ref{fig:method}.
The video branch predicts future visual latents from current observations and compact visual context.
The action branch combines the resulting dynamics features with the current state to generate actions.
The branches have separate parameters and are connected through directed video-to-action attention.
Within the action branch, shared task-space mappings capture common motion semantics, while embodiment-specific mappings retain the controls needed for execution.
Both branches are conditioned on the task instruction and trained with a joint flow-matching objective.

\subsection{Grounding Dynamics in Visual Context}
\label{sec:method_context_dynamics}

Shared dynamics learning must account for embodiment-related differences in motion and the resulting changes in the scene.
A sequence of observations provides visual context about motion direction and embodiment-related motion patterns.
This context grounds future prediction in observed motion, with the hypothesis that it helps a shared model account for embodiment differences while learning transferable dynamics.
Visual context also reveals motion trends that may be ambiguous from the current observation alone, reducing temporal ambiguity in future prediction.

\vspace{0.05in}
\noindent \textbf{Context Packing.}
Longer observation sequences provide temporal context for dynamics prediction, but processing every observation at full resolution is costly.
We adopt the multi-scale context packing principle of FramePack~\cite{zhang2025framepack}, which represents input frames with different token budgets through spatiotemporal compression.
We adapt this principle to construct compacted visual context for shared dynamics learning.
A frozen causal video autoencoder maps a context window of $N=4L+1$ sampled frames into $L+1$ visual latents, denoted by $Z_t$ for the current observation time $t$.
We retain the oldest and most recent latents at the finest scale and compress the intermediate latents according to their temporal distance from the current observation.
The packed context is
\begin{equation}
    C_t = \operatorname{Concat}\!\left[
        \mathcal{P}_1(Z_t^{\mathrm{end}}),\,
        \mathcal{P}_2(Z_t^{\mathrm{near}}),\,
        \mathcal{P}_4(Z_t^{\mathrm{far}})
    \right],
    \label{eq:memory_packing}
\end{equation}
where $Z_t^{\mathrm{end}}$ contains the two endpoints, and $Z_t^{\mathrm{near}}$ and $Z_t^{\mathrm{far}}$ contain the more recent and earlier intermediate latents, respectively.
Each $\mathcal{P}_s$ is a trainable 3D projection with kernel and stride $(s,2s,2s)$ in temporal, height, and width dimensions.
Thus, the endpoints retain spatial detail, while intermediate observations are summarized more compactly across space and time.
The projections are initialized from the pretrained video patch embedding by expanding its kernel and normalizing by the expansion volume.

Compression should preserve when an observation occurred as well as what it depicts.
We assign rotary position encodings using each latent's temporal offset from the current observation and pool these encodings over the corresponding compression cells.
The packed tokens enter the video branch as observed context for future prediction.
This gives the dynamics model access to embodiment-related motion patterns over longer time spans.

\subsection{Grounding Actions in Task-Space Motion}
\label{sec:method_action_representation}

Joint coordinates differ in dimension and meaning across embodiments.
Placing them in a common vector enables joint training but does not establish a physical correspondence.
End-effector (EEF) motion provides a common task-space description, although it does not fully specify arm joint signals, gripper opening and closing, or finger articulation.
We therefore first learn shared EEF motion from heterogeneous data, then adapt the model to the controls of a target embodiment.

\vspace{0.05in}
\noindent \textbf{Shared EEF Pre-training.}
We represent EEF motion by $x_k$, which contains the end-effector pose at step $k$.
Poses are expressed in the camera frame of the current observation.
Using consistent coordinate conventions makes these quantities geometrically comparable across embodiments.

During cross-embodiment co-training, the action branch takes EEF motion as its action input and prediction target.
A shared encoder $f_s$ maps $x_k$ to an action token:
\begin{equation}
    z_k = f_s(x_k) + \mathbf{b}.
    \label{eq:anchored_encoding}
\end{equation}
where $\mathbf{b}$ is a learnable embedding that is replaced by embodiment-specific control features during post-training.
The tokens are processed by a shared action transformer.
Given its output $h_k$, a shared prediction head estimates the EEF flow velocity:
\begin{equation}
    \hat{u}_{x,k} = g_s(h_k).
\end{equation}
Both $f_s$ and $g_s$ are shared across embodiments.
This stage uses no joint-control inputs or targets, concentrating action learning on a common task-space description.

\vspace{0.05in}
\noindent \textbf{Adaptation to Embodiment-Specific Control.}
During target-embodiment post-training, we extend the action representation to $a_k^e=(x_k,q_k^e)$.
Here, $q_k^e$ contains the embodiment-specific controls, including arm joint commands, gripper commands, and finger-joint commands for dexterous hands.
An embodiment-specific encoder $f_e$ replaces the learnable embedding in Eq.~\ref{eq:anchored_encoding}:
\begin{equation}
    z_k^e = f_s(x_k) + f_e(q_k^e).
\end{equation}
where $f_e(q_k^e)$ has the same feature dimension as $\mathbf{b}$.
The action transformer retains the same structure.
Its output $h_k^e$ is decoded into EEF and embodiment-specific control predictions:
\begin{equation}
    \hat{u}_{x,k} = g_s(h_k^e), \qquad \hat{u}_{q,k}^e = g_e(h_k^e).
\end{equation}
where $\hat{u}$ denotes the flow velocity used to generate actions.
We jointly optimize the shared modules and the embodiment-specific encoder and prediction head during post-training.
The shared EEF prediction remains supervised, while the additional control prediction supports execution on the target robot.
Our main setting executes the generated joint-space commands.

\begin{table*}[t]
\centering
\caption{\textbf{Performance comparison on RoboDojo.}
Training data scale is reported in hours, with egocentric human data (Ego) followed by robot data (Robot).
Score and success rate (SR) are reported for each category and overall.
Baseline results are from the leaderboard.
}
\label{table:robodojo_comparison}
\setlength{\tabcolsep}{1.2mm}
\resizebox{\textwidth}{!}{%
\begin{tabular}{l*{14}{c}}
\toprule
\multirow{2}{*}{\textbf{Method}}
& \multicolumn{2}{c}{\textbf{Data Scale}}
& \multicolumn{2}{c}{\textbf{Generalization}}
& \multicolumn{2}{c}{\textbf{Precision}}
& \multicolumn{2}{c}{\textbf{Long-Horizon}}
& \multicolumn{2}{c}{\textbf{Memory}}
& \multicolumn{2}{c}{\textbf{Open}}
& \multicolumn{2}{c}{\textbf{Average}} \\
\cmidrule(lr){2-3}\cmidrule(lr){4-5}\cmidrule(lr){6-7}\cmidrule(lr){8-9}
\cmidrule(lr){10-11}\cmidrule(lr){12-13}\cmidrule(lr){14-15}
& Ego & Robot & Score & SR & Score & SR & Score & SR & Score & SR & Score & SR & Score & SR \\
\midrule
$\pi_{0.5}$ & -- & -- & 13.38 & 8.17 & 12.40 & 5.50 & 23.54 & 14.67 & 5.89 & 4.67 & 1.98 & 1.67 & 11.44 & 6.93 \\
Spatial Forcing & -- & -- & 14.12 & 9.34 & 17.32 & 10.58 & 23.26 & 14.58 & 5.43 & 4.11 & 1.78 & 1.58 & 12.38 & 8.04 \\
Hy-0.5-VLA & -- & -- & 11.78 & 8.39 & 13.81 & 8.00 & 25.74 & 14.92 & 13.37 & 12.11 & 0.65 & 0.58 & 13.07 & 8.80 \\
Xiaomi-1 & 100K & 7.2K & 23.54 & 17.00 & 26.69 & 18.83 & 38.39 & 23.67 & 7.81 & 6.56 & 3.94 & 3.58 & 20.07 & 13.93 \\
GalaxeaVLA-0.5 & -- & -- & 18.46 & 12.83 & 28.25 & 20.42 & 44.12 & 32.25 & 8.61 & 7.33 & 1.73 & 1.58 & 20.23 & 14.88 \\
ME-Brain-1.0 & -- & -- & 21.81 & 15.34 & 24.23 & 15.92 & 32.96 & 20.58 & 23.53 & 22.78 & 5.83 & 5.33 & 21.67 & 15.99 \\
Meituan-0 & -- & -- & 16.31 & 10.50 & 21.24 & 11.17 & 27.07 & 13.92 & 39.52 & 39.22 & 4.28 & 3.83 & 21.68 & 15.73 \\
DM0.5 & -- & -- & 15.78 & 10.95 & 24.82 & 16.75 & 33.70 & 19.50 & 47.74 & 47.44 & 2.43 & 2.08 & 24.90 & 19.34 \\
GPT-6 Astra & -- & -- & 33.36 & 30.50 & 12.65 & 4.00 & 21.45 & 8.25 & 43.04 & 38.67 & 34.36 & 31.00 & 28.97 & 22.48 \\
\midrule
FastWAM & \multicolumn{2}{c}{\small{\textit{w/o.} pretrain}} & 5.87 & 3.83 & 5.56 & 1.25 & 16.97 & 8.25 & 2.75 & 1.67 & 0.78 & 0.75 & 6.39 & 3.15 \\
OpenWAM-$\alpha$ & 1.4K & 4.9K & 20.71 & 14.83 & 18.45 & 9.25 & 34.93 & 25.33 & 10.41 & 9.11 & 1.41 & 1.08 & 17.18 & 11.92 \\
Ego4WAM & 15K & 90 & 17.19 & 12.17 & 31.16 & 22.25 & 44.16 & 29.75 & 8.37 & 7.33 & 0.55 & 0.50 & 20.29 & 14.35 \\
\midrule
\textbf{WAX} (Ours) & 10K & 250 &21.06 & 15.33 & 34.33 & 24.25 & 44.93 & 30.50 & 39.28 & 39.00 & 1.52 & 1.20 & 28.22 & 22.06 \\
\bottomrule
\end{tabular}%
}
\end{table*}

\subsection{Joint World-Action Learning}
\label{sec:method_cotraining}

The video branch learns future dynamics conditioned on visual context, while the action branch learns motion and control using the representation above.
We train both branches with future prediction objectives and allow action generation to use the video branch's future features.

\vspace{0.05in}
\noindent \textbf{Directed Video-to-Action Attention.}
Throughout denoising, the action branch can attend to current and future video features.
The video branch reads visual context but does not attend to future actions.
Actions therefore receive temporal context through video features, together with features of the predicted future.
Observed-context features cannot attend to generated future features.
This attention structure lets visual prediction inform action generation without requiring a completed video rollout.
To distinguish future visual supervision from explicit conditioning on future features, our video-to-action conditioning ablation restricts action attention to current-frame video features while retaining the future video prediction objective.

\vspace{0.05in}
\noindent \textbf{Joint Training Objective.}
We use flow matching for both future visual latents and action chunks.
For modality $m\in\{v,a\}$, let $Y_m$ denote the corresponding target.
We independently sample Gaussian noise $\epsilon_m$ and a noise level $\tau_m$ for each modality:
\begin{equation}
    \widetilde{Y}_m = (1-\tau_m)Y_m + \tau_m\epsilon_m, \qquad u_m = \epsilon_m-Y_m.
\end{equation}
The model predicts $u_m$ from the noisy targets, conditioned on the task instruction and clean observations, visual context, and embodiment state.
The joint objective is
\begin{equation}
    \mathcal{L} = \sum_{m\in\{v,a\}}\lambda_m \mathbb{E}\!\left[w_m(\tau_m)\|\hat{u}_m-u_m\|_{M_m}^{2}\right],
    \label{eq:training_loss}
\end{equation}
where $\lambda_m$ balances the modalities, $w_m$ is a noise-dependent weight, and $M_m$ masks invalid targets.
For actions, the error is averaged over available dimensions at each step and then over valid steps.
Inactive controls and temporal padding are excluded, allowing heterogeneous data with different action annotations to train the shared backbone.

\vspace{0.05in}
\noindent \textbf{Training and Inference.}
Training consists of three stages.
We first pre-train the video branch on manipulation videos using context-conditioned future prediction.
We then co-train the video and action branches on human and robot data with Eq.~\ref{eq:training_loss}, using EEF motion as the action input and prediction target.
Finally, we introduce embodiment-specific joint and gripper commands during target-embodiment post-training, jointly optimizing the shared and embodiment-specific modules as described in Sec.~\ref{sec:method_action_representation}.
At inference, both branches iteratively denoise their predictions under the observed context.
The robot executes the generated action chunk in a receding-horizon loop.
Data composition and evaluation protocols are summarized in Sec.~\ref{sec:experimental_setup} and detailed in Appendix~\ref{sec:supp_implementation}.

\section{Experiments}
\label{sec:experiments}

Our experiments address three questions about grounding shared world-action representations across embodiments:
\begin{enumerate}[leftmargin=*, nosep]
    \item Can WAX generalize across manipulation tasks and adapt to different robot embodiments? (Sec.~\ref{sec:cross_embodiment_results})
    \item How do visual context, video pre-training, and predicted future features benefit action generation? (Sec.~\ref{sec:context_dynamics})
    \item What action information should be shared across embodiments, and when should embodiment-specific control supervision be introduced? (Sec.~\ref{sec:anchored_action})
\end{enumerate}

\begin{table*}[t]
\centering
\caption{
\textbf{Performance comparison on DexJoCo, rand-obj setting.}
Average w/ iPad covers all eleven tasks, and Average w/o iPad excludes iPad.
Averages are unweighted means of task success rates.
$^{\dagger}$One policy for all tasks.
$^{\S}$With simulated tactile input.
}
\label{table:dexjoco_rand_obj}

\setlength{\tabcolsep}{4pt}

\resizebox{\textwidth}{!}{%
\begin{tabular}{l*{13}{c}}
\toprule
\multirow{2}{*}{\textbf{Method}}
& \multicolumn{6}{c}{\textbf{Single-arm}}
& \multicolumn{5}{c}{\textbf{Bimanual}}
& \multicolumn{2}{c}{\textbf{Average}} \\
\cmidrule(lr){2-7}
\cmidrule(lr){8-12}
\cmidrule(lr){13-14}
& Hammer & Mouse & Bucket & Tongs & Glasses & Water
& iPad & Hanoi & Assembly & Microwave & Photo & w/ iPad & w/o iPad \\
\midrule

DP-T
& 81.3 & 62.0 & 83.3 & 22.7 & 53.3 & 84.0
& 8.0 & 24.7 & 4.7 & 73.3 & 56.7 & 50.4 & 54.6 \\

DP-C
& 58.7 & 74.0 & 70.0 & 57.3 & 54.0 & 63.3
& 52.0 & 12.7 & 3.3 & 54.0 & 24.0 & 47.6 & 47.1 \\

ACT
& 50.0 & 61.3 & 64.0 & 31.3 & 47.3 & 47.3
& 9.3 & 6.0 & 0.0 & 66.0 & 7.3 & 35.5 & 38.1 \\

$\pi_{0.5}$
& 84.7 & 64.7 & 84.0 & 24.0 & 72.0 & 88.7
& 36.0 & 23.3 & 2.7 & 60.0 & 54.7 & 54.1 & 55.9 \\

GR00T N1.5
& 67.3 & 85.3 & 72.0 & 12.7 & 27.3 & 72.7
& 12.7 & 0.7 & 0.7 & 50.7 & 40.7 & 40.2 & 43.0 \\

GR00T N1.6
& 58.0 & 66.0 & 94.0 & 33.3 & 51.3 & 77.3
& - & 24.7 & 4.0 & 76.7 & 30.0 & - & 51.5 \\

PointWAM
& 82.0 & 89.3 & 96.7 & 50.0 & 62.0 & 94.7
& - & 36.0 & 11.3 & 72.0 & 24.0 & - & 61.8 \\

\midrule

DP-T$^{\dagger}$
& 58.7 & 38.7 & 55.3 & 6.0 & 11.3 & 60.0
& 0.0 & 8.0 & 1.3 & 42.7 & 28.0 & 28.2 & 31.0 \\

$\pi_{0.5}$$^{\dagger}$
& 74.7 & 48.0 & 60.7 & 44.0 & 28.0 & 79.3
& 0.0 & 4.7 & 4.0 & 34.7 & 7.3 & 35.0 & 38.5 \\

GR00T N1.6$^{\dagger}$
& 82.0 & 67.3 & 88.7 & 28.0 & 52.0 & 82.7
& - & 34.0 & 6.0 & 78.7 & 53.3 & - & 57.3 \\

DECO$^{\dagger}$
& 68.0 & 90.0 & 80.0 & 46.0 & 50.0 & 88.0
& 40.0 & 18.0 & 0.0 & 64.0 & 76.0 & 56.4 & 58.0 \\

DECO.p$^{\dagger\S}$
& 76.0 & 80.0 & 84.0 & 60.0 & 62.0 & 76.0
& 32.0 & 24.0 & 6.0 & 68.0 & 68.0 & 57.8 & 60.4 \\

Fast-WAM$^{\dagger}$
& 43.3 & 77.3 & 81.3 & 47.3 & 62.7 & 42.7
& - & 42.0 & 2.7 & 88.7 & 40.7 & - & 52.9 \\

PointWAM$^{\dagger}$
& 85.3 & 97.3 & 98.0 & 52.0 & 74.0 & 86.7
& - & 50.0 & 9.3 & 84.0 & 53.3 & - & 69.0 \\

ME-Dex$^{\dagger\S}$
& 86.0 & 76.0 & 92.0 & 92.0 & 56.0 & 72.0
& 48.0 & 32.0 & 28.0 & 88.0 & 48.0 & 65.3 & 67.0 \\

\textbf{WAX$^{\dagger}$} (Ours)
& 84.0 & 80.7 & 94.7 & 80.0 & 75.3 & 84.0
& 73.3 & 40.0 & 11.3 & 82.0 & 83.3 & 71.7 & 71.5 \\

\bottomrule
\end{tabular}%
}
\end{table*}

\subsection{Experimental Setup}
\label{sec:experimental_setup}

\vspace{0.05in}
\noindent \textbf{Training Data and Protocol.}
Our training pipeline uses about 10,000 hours of human manipulation data and only 250 hours of robot data, covering humans, gripper robots, and dexterous-hand robots.
Human and robot videos capture diverse manipulation behaviors and embodiment-related motion patterns.
Available human motion annotations and robot action labels support shared motion learning, while robot data also provide embodiment-specific control supervision.
Following Sec.~\ref{sec:method_cotraining}, we first pre-train the world branch with context-conditioned future video prediction, then jointly train the world and action branches with shared EEF supervision, and finally introduce embodiment-specific joint supervision during target-robot adaptation while retaining EEF supervision.
We adapt a common pretrained checkpoint separately to each target robot.
Separate ablation configurations examine the two grounding mechanisms and their training choices.

\vspace{0.05in}
\noindent \textbf{Benchmarks and Metrics.}
We consider RoboDojo, DexJoCo, HandsOn, and Mind2Act World.
RoboDojo measures gripper manipulation across Generalization, Precision, Long-Horizon, Memory, and Open categories; we report both benchmark scores and success rates (SR).
DexJoCo evaluates dexterous manipulation on six single-arm and five bimanual tasks under the \textit{rand-obj} setting.
We report task success rates and distinguish averages over all eleven tasks from those excluding iPad.
HandsOn Core-50 evaluates dexterous manipulation across Primitive, Functional, and Contact-rich task categories.
Mind2Act World~\cite{huang2026mind2actworld} evaluates memory and reasoning (Mind), physical execution (Act), and their composition (Mind2Act) through 30 tasks at three difficulty levels in Clean and Random settings. We report Clean-only Score and SR for each view and overall, aggregated across three difficulty levels.
The RoboDojo ablations cover Generalization, Precision, Long-Horizon, and Memory.
The w/o memory columns exclude the Memory category and average the remaining three categories; they refer to the evaluation aggregate, not the model's use of visual context.

\subsection{Cross-Embodiment Manipulation}
\label{sec:cross_embodiment_results}

These evaluations examine whether a common learning framework can support both gripper manipulation and dexterous control after embodiment adaptation.
The benchmarks emphasize complementary requirements, from temporal reasoning to coordinated hand motion.

\vspace{0.05in}
\noindent \textbf{RoboDojo.}
Table~\ref{table:robodojo_comparison} compares WAX with representative manipulation models across the five benchmark categories.
Baseline results are taken from the RoboDojo leaderboard~\cite{chen2026robodojo}.
The categories cover task generalization, precise control, long-horizon operation, memory, and open-ended manipulation.
WAX achieves an average Score of 28.22 and SR of 22.06\%, compared with 17.18 and 11.92\% for OpenWAM-$\alpha$, and 20.29 and 14.35\% for Ego4WAM.
Tables~\ref{tab:context_dynamics} and~\ref{tab:anchored_action} further examine the contributions of visual context, predicted future features, and shared task-space action representations on this benchmark.

\vspace{0.05in}
\noindent \textbf{DexJoCo.}
Table~\ref{table:dexjoco_rand_obj} evaluates WAX on single-arm and bimanual dexterous manipulation with one policy across all eleven tasks.
Baseline results are taken from the DexJoCo report~\cite{wang2026dexjoco}, except for GR00T N1.6, Fast-WAM, and PointWAM results from PointWAM~\cite{park2026pointwam}, DECO results from DECO~\cite{li2026deco}, and DECO.p and ME-Dex results from ME-Dex~\cite{zhang2026me}. The two average columns report results over all eleven tasks and over the ten tasks excluding iPad.
WAX achieves 71.7\% average SR, compared with 65.3\% for ME-Dex, a gain of 6.4 percentage points.
These results show that the shared learning framework can be adapted to coordinated single-arm and bimanual dexterous manipulation.

\vspace{0.05in}
\noindent \textbf{HandsOn.}
Table~\ref{tab:handson_main} compares success rates on HandsOn Core-50.
Baseline results and task categories follow HandsOn~\cite{luo2026handson}. WAX averages the integer per-task success rates reported in Appendix~\ref{sec:handson_full_results}.
WAX achieves a task-macro average of 40.56\%, compared with 29.06\% for OpenWAM, the strongest baseline in this comparison.
WAX achieves average SRs of 61.2\%, 31.7\%, and 27.8\% on Primitive, Functional, and Contact-rich tasks, respectively, exceeding the compared baselines in all three categories.
These results demonstrate the effectiveness of WAX on tasks requiring finger coordination in addition to EEF motion.
\begin{table}[t]
\centering
\caption{\textbf{Performance comparison on HandsOn Core-50.}
Success rates (\%) are averaged over Primitive (17 tasks), Functional (18), Contact-rich (15), and all 50 tasks. All @1$\times$ measures success within the expert 75th-percentile duration.}
\label{tab:handson_main}
\footnotesize
\setlength{\tabcolsep}{2pt}
\resizebox{\columnwidth}{!}{%
\begin{tabular}{@{}lccccc@{}}
\toprule
\textbf{Method} & \textbf{Primitive} & \textbf{Functional} & \textbf{Contact-rich} & \textbf{All} & \textbf{All}@1$\times$ \\
\midrule
Spatial Forcing & 17.9 & 8.5 & 10.9 & 12.4 & 5.6 \\
HY-Embodied & 27.1 & 13.3 & 16.4 & 18.9 & 11.0 \\
LingBot-VLA & 26.9 & 14.3 & 17.9 & 19.7 & 12.0 \\
DM0.5 & 37.7 & 10.0 & 16.7 & 21.4 & 10.9 \\
$\pi_{0.5}$ & 40.4 & 14.6 & 19.7 & 24.9 & 14.6 \\
Motus & 30.1 & 11.5 & 12.3 & 18.1 & 5.4 \\
FastWAM & 42.7 & 20.2 & 15.3 & 26.4 & 10.2 \\
OpenWAM & 40.8 & 23.8 & 22.1 & 29.1 & 8.3 \\
\midrule
\textbf{WAX} (Ours) & \textbf{61.2} & \textbf{31.7} & \textbf{27.8} & \textbf{40.6} & \textbf{27.8}\\
\bottomrule
\end{tabular}%
}
\end{table}

\vspace{0.05in}
\noindent \textbf{Mind2Act World.}
Mind2Act World complements the manipulation benchmarks by separating memory and reasoning, physical execution, and tasks requiring both. This provides an additional setting for evaluating whether visual context and shared action representations support control when decisions depend on previous observations and their outcomes. Table~\ref{tab:mind2act_main} reports Clean-only results, with baseline values from the official leaderboard~\cite{huang2026mind2actworld}. WAX obtains an Overall Score of 16.81 and an Overall SR of 16.89\% on 900 public Clean validation instances; the baselines use 4,500 official Clean evaluation instances (Appendix~\ref{sec:supp_implementation}).
\begin{table}[t]
\centering
\caption{\textbf{Performance comparison on Mind2Act World.}
Clean setting, aggregated across three difficulty levels. Each cell reports Score / SR (\%). Overall Score weights Mind, Act, and Mind2Act by 0.25, 0.25, and 0.50.}
\label{tab:mind2act_main}
\footnotesize
\setlength{\tabcolsep}{2.7pt}
\resizebox{\columnwidth}{!}{%
\begin{tabular}{@{}lcccc@{}}
\toprule
\textbf{Method} & \textbf{Mind} & \textbf{Act} & \textbf{Mind2Act} & \textbf{Overall} \\
\midrule
FastWAM & 1.98 / 1.53 & 13.30 / 10.73 & 1.32 / 0.93 & 4.48 / 4.40 \\
G0.5 & 3.69 / 2.73 & 16.69 / 14.13 & 3.16 / 2.33 & 6.67 / 6.40 \\
X-VLA & 2.09 / 1.60 & 23.20 / 21.07 & 0.87 / 0.27 & 6.76 / 7.64 \\
Liber-0 Lite & 2.88 / 2.13 & 20.62 / 18.67 & 2.58 / 1.87 & 7.16 / 7.56 \\
OpenWAM & 4.47 / 3.87 & 22.39 / 19.47 & 3.99 / 2.93 & 8.71 / 8.76 \\
$\pi_{0.5}$ & 6.60 / 5.47 & 16.75 / 12.67 & 6.21 / 4.53 & 8.94 / 7.56 \\
KinRT & 7.87 / 6.47 & 17.81 / 14.00 & 5.28 / 3.80 & 9.06 / 8.09 \\
InternW0-$\Delta$ & 6.04 / 5.20 & 20.90 / 18.20 & 4.88 / 3.73 & 9.17 / 9.04 \\
\midrule
\textbf{WAX} (Ours) & \textbf{15.01 / 12.67} & \textbf{35.64 / 31.33} & \textbf{8.30 / 6.67} & \textbf{16.81 / 16.89} \\
\bottomrule
\end{tabular}%
}
\end{table}

\subsection{Grounding Dynamics in Visual Context}
\label{sec:context_dynamics}

Table~\ref{tab:context_dynamics} evaluates the control benefits of grounding dynamics learning in visual context and conditioning actions on predicted future features.
The configurations vary visual context availability, world-branch initialization, and action conditioning.
Wan denotes the original initialization, and Ours denotes additional manipulation-video pre-training.
Base conditions actions on current-frame video features; Joint additionally uses predicted future features.
When visual context is enabled, both variants receive it through the world branch.
We assess these choices through downstream manipulation performance.
All variants use the same unified 80D action representation and skip cross-embodiment action co-training, isolating the dynamics-related choices.

\vspace{0.05in}
\noindent \textbf{Visual Context.}
To assess gains beyond explicitly memory-dependent tasks, we average Generalization, Precision, and Long-Horizon in the w/o memory columns.
With predicted future features guiding action generation, visual context improves this three-category average SR from 15.03\% to 18.83\% (D6 versus D8), while Score rises from 23.20 to 28.24.
Without predicted future features in the action branch, visual context improves the same average SR from 10.39\% to 14.94\% and Score from 15.70 to 22.70 (D5 versus D7).
Both comparisons improve each of the three categories, showing that the benefit of visual context extends beyond explicitly memory-dependent tasks.
Visual context also improves Memory SR from 8.33\% to 26.67\% with Joint conditioning and from 3.33\% to 24.67\% with Base conditioning.
Across all four categories, D8 improves on D6 from 13.35\% to 20.79\% average SR, a relative gain of 55.7\%.
The same trend holds with Wan initialization: visual context raises the three-category average SR from 2.81\% to 6.50\% for Base and from 9.17\% to 14.83\% for Joint.
These results support grounding dynamics learning in visual context to improve control.

\begin{table*}[t]
\centering
\caption{
\textbf{Grounding dynamics in visual context on RoboDojo.}
All variants skip cross-embodiment video--action co-training and are directly post-trained on RoboDojo from their respective video initializations. Average equally weights all four categories; w/o memory equally weights Generalization, Precision, and Long-Horizon.}

\label{tab:context_dynamics}
\setlength{\tabcolsep}{1.2mm}
\resizebox{\textwidth}{!}{%
\begin{tabular}{cccc*{12}{c}}
\toprule
\multirow{2}{*}{\textbf{ID}} & \multirow{2}{*}{\textbf{Context}} & \multirow{2}{*}{\textbf{Dynamics}} & \multirow{2}{*}{\textbf{Condition}} & \multicolumn{2}{c}{\textbf{Generalization}} & \multicolumn{2}{c}{\textbf{Precision}} & \multicolumn{2}{c}{\textbf{Long-Horizon}} & \multicolumn{2}{c}{\textbf{Memory}} & \multicolumn{2}{c}{\textbf{Average}} & \multicolumn{2}{c}{\textbf{\textit{Avg w/o.} Memory}} \\
\cmidrule(lr){5-6}\cmidrule(lr){7-8}\cmidrule(lr){9-10}\cmidrule(lr){11-12}\cmidrule(lr){13-14}\cmidrule(lr){15-16}
 &  &  &  & Score & SR & Score & SR & Score & SR & Score & SR & Score & SR & Score & SR \\
\midrule
D1 & - & Wan & Base & 2.99 & 1.17 & 6.39 & 2.50 & 10.60 & 4.75 & 2.82 & 2.67 & 5.70 & 2.77 & 6.66 & 2.81 \\
D2 & - & Wan & Joint & 6.28 & 3.50 & 14.33 & 8.00 & 23.51 & 16.00 & 6.92 & 5.67 & 12.76 & 8.29 & 14.71 & 9.17 \\
D3 & $\checkmark$ & Wan & Base & 7.98 & 6.00 & 12.58 & 6.50 & 15.88 & 7.00 & 21.95 & 21.33 & 14.60 & 10.21 & 12.14 & 6.50 \\
D4 & $\checkmark$ & Wan & Joint & 12.61 & 9.00 & 21.55 & 14.00 & 36.20 & 21.50 & 30.92 & 30.67 & 25.32 & 18.79 & 23.45 & 14.83 \\
D5 & - & Ours & Base & 9.23 & 5.67 & 18.06 & 12.50 & 19.81 & 13.00 & 3.70 & 3.33 & 12.70 & 8.63 & 15.70 & 10.39 \\
D6 & - & Ours & Joint & 15.89 & 11.33 & 21.70 & 14.00 & 32.01 & 19.75 & 9.43 & 8.33 & 19.76 & 13.35 & 23.20 & 15.03 \\
D7 & $\checkmark$ & Ours & Base & 12.73 & 8.33 & 25.26 & 17.25 & 30.10 & 19.25 & 24.97 & 24.67 & 23.26 & 17.38 & 22.70 & 14.94 \\
D8 & $\checkmark$ & Ours & Joint & 17.18 & 11.74 & 29.93 & 21.00 & 37.63 & 23.75 & 26.87 & 26.67 & 27.90 & 20.79 & 28.24 & 18.83 \\
\bottomrule
\end{tabular}%
}
\end{table*}

\begin{table*}[t]
\centering
\caption{\textbf{Grounding actions in shared end-effector motion on RoboDojo.}
All variants use 2K hours of egocentric human data during cross-embodiment co-training.
$U_s$ denotes unified 80D actions, $E_s$ shared EEF motion, and $J_e$ embodiment-specific joint controls; $(E,J)_e$ denotes embodiment-specific EEF and joint mappings.}
\label{tab:anchored_action}
\setlength{\tabcolsep}{2mm}
\resizebox{\textwidth}{!}{%
\begin{tabular}{cllc*{10}{c}}
\toprule
\multirow{2}{*}{\textbf{ID}} & \multirow{2}{*}{\textbf{Co-train}} & \multirow{2}{*}{\textbf{Post-train}} & \multirow{2}{*}{\textbf{Control}} & \multicolumn{2}{c}{\textbf{Generalization}} & \multicolumn{2}{c}{\textbf{Precision}} & \multicolumn{2}{c}{\textbf{Long-Horizon}} & \multicolumn{2}{c}{\textbf{Memory}} & \multicolumn{2}{c}{\textbf{Average}} \\
\cmidrule(lr){5-6}\cmidrule(lr){7-8}\cmidrule(lr){9-10}\cmidrule(lr){11-12}\cmidrule(lr){13-14}
 &  &  &  & Score & SR & Score & SR & Score & SR & Score & SR & Score & SR \\
\midrule
A1 & $U_s$ & $U_s$ & Joint & 17.42 & 11.58 & 29.95 & 20.25 & 36.61 & 21.25 & 24.65 & 24.33 & 27.16 & 19.35 \\
A2 & $J_e$ & $J_e$ & Joint & 15.51 & 10.83 & 29.05 & 19.50 & 36.53 & 22.00 & 29.38 & 28.67 & 27.62 & 20.25 \\
A3 & $(E,J)_e$ & $(E,J)_e$ & Joint & 17.07 & 12.08 & 33.15 & 24.50 & 32.03 & 19.50 & 33.70 & 33.33 & 28.99 & 22.35 \\
A4 & $E_s + J_e$ & $E_s + J_e$ & Joint & 17.26 & 11.50 & 26.35 & 17.50 & 36.73 & 21.25 & 29.57 & 29.33 & 27.48 & 19.90 \\
A5 & $E_s$ & $E_s + J_e$ & Joint & 20.94 & 15.50 & 32.66 & 22.25 & 44.59 & 30.25 & 32.95 & 32.67 & 32.79 & 25.17 \\
A6 & $E_s$ & $E_s$ & EEF & 22.18 & 16.33 & 31.58 & 22.50 & 40.76 & 27.25 & 33.30 & 33.00 & 31.95 & 24.77 \\
\bottomrule
\end{tabular}%
}
\vspace{-1em}
\end{table*}

\vspace{0.05in}
\noindent \textbf{Video-to-Action Information Flow.}
With manipulation-video pre-training and visual context, conditioning actions on predicted future features achieves 20.79\% average SR, compared with 17.38\% using current-frame features alone (D8 versus D7), a gain of 3.41 percentage points.
Average Score also rises from 23.26 to 27.90.
All four reported categories improve, with the largest gain in Long-Horizon tasks, from 19.25\% to 23.75\%.
This comparison supports the value of predicted future features beyond context-conditioned current-frame features.
Future-video conditioning also improves average SR without visual context, from 8.63\% to 13.35\% (D5 versus D6).
With Wan initialization and visual context, Joint also improves average SR over Base, from 10.21\% to 18.79\% (D3 versus D4).
With Wan initialization and no visual context, Joint improves average SR from 2.77\% to 8.29\% (D1 versus D2).
The gains across these settings show that predicted dynamics provide useful information, although the gain does not consistently increase with manipulation-video pre-training.

\vspace{0.05in}
\noindent \textbf{Manipulation-Video Pre-training.}
With visual context, manipulation-video pre-training improves the three-category average SR excluding Memory from 6.50\% to 14.94\% for Base (D3 versus D7) and from 14.83\% to 18.83\% for Joint (D4 versus D8).
Generalization, Precision, and Long-Horizon SR improve in both comparisons.
Without visual context, pre-training raises the three-category average SR from 2.81\% to 10.39\% for Base and from 9.17\% to 15.03\% for Joint.
The gains are not uniform across all categories: Memory SR rises for Base but decreases from 30.67\% to 26.67\% for Joint.
Manipulation-video pre-training and visual context thus provide complementary control benefits in the evaluated settings.

\subsection{Grounding Actions in Shared EEF Motion}
\label{sec:anchored_action}

Table~\ref{tab:anchored_action} examines how comparable motion semantics and embodiment-specific control supervision contribute to action learning.
We compare five representations.
\emph{Unified 80D} ($U_s$) uses a shared encoder and decoder for a fixed 80-dimensional action layout.
\emph{Specific joints} ($J_e$) uses embodiment-specific mappings of joint controls.
\emph{Specific full} ($(E,J)_e$) encodes both EEF motion and joint controls through embodiment-specific mappings.
\emph{Shared EEF + specific controls} ($E_s+J_e$) shares the EEF encoder and decoder while retaining embodiment-specific control mappings.
\emph{Shared EEF only} ($E_s$) uses EEF inputs and targets, with the learnable embedding $\mathbf{b}$ in place of control features.

\vspace{0.05in}
\noindent \textbf{Shared Task-Space Motion.}
Including task-space motion in embodiment-specific mappings raises average SR from 20.25\% to 22.35\% (A2 versus A3).
However, sharing the task-space mappings while retaining embodiment-specific joint supervision throughout action co-training yields 19.90\% (A4).
The strongest result, 25.17\%, comes from grounding action co-training in shared EEF motion and introducing embodiment-specific joint supervision during adaptation (A5).
Relative to the unified-layout baseline trained with the same three-stage schedule (A1), average SR rises from 19.35\% to 25.17\%, a relative improvement of 30.1\%.
These results support learning shared motion semantics with a suitable training schedule: sharing task-space mappings alone does not account for the gains.

\vspace{0.05in}
\noindent \textbf{Embodiment-Specific Action Supervision.}
Rows A4 and A5 both combine shared EEF supervision with embodiment-specific joint supervision during adaptation, but A5 introduces joint supervision only at this stage.
The staged configuration reaches 25.17\% average SR versus 19.90\%, a gap of 5.27 percentage points.
It improves all four reported categories, including Long-Horizon SR from 21.25\% to 30.25\%.
This comparison supports grounding cross-embodiment action learning in shared task-space motion before introducing embodiment-specific joint supervision during adaptation.

\vspace{0.05in}
\noindent \textbf{Transfer to Embodiment-Specific Control.}
Rows A5 and A6 adapt the same checkpoint pretrained with shared EEF supervision to joint-space and task-space control, respectively.
Their average success rates are close: 25.17\% for joint control and 24.77\% for task-space control, a difference of 0.40 percentage points.
Joint control achieves higher Long-Horizon SR, while task-space control is slightly higher in the other reported categories.
The corresponding average scores are 32.79 and 31.95.
These results show that the shared-motion checkpoint supports both joint-space and end-effector control after adaptation.
Together with the dexterous benchmarks, they support grounding action learning in comparable motion semantics while retaining the controls required by each embodiment.

\section{Conclusion}
\label{sec:conclusion}

We presented WAX, a world-action model that learns shared representations across human and diverse robot embodiments by grounding action learning in task-space motion and dynamics learning in visual context.
A staged action-learning framework first learns shared EEF motion, then introduces embodiment-specific controls during adaptation while retaining task-space supervision.
Visual context conditions future video prediction on motion trends and embodiment-related motion patterns, while directed video-to-action attention makes predicted future features available for action generation.
Experiments across gripper and dexterous-hand manipulation demonstrate the effectiveness of this approach.
Comprehensive ablations support the benefits of both grounding mechanisms and of learning shared task-space motion before adapting to embodiment-specific control.
These findings suggest that physically grounded representations can organize diverse manipulation experience while preserving the controls required by each robot.
Future work will examine transfer to broader real-world settings and complete the full official Mind2Act evaluation.

{
    \small
    \bibliographystyle{ieeenat_fullname}
    \bibliography{main}

@STRING{NeurIPS = {NeurIPS}}

@STRING{ICLR = {ICLR}}

@STRING{ICRA = {ICRA}}

@article{wang2026dexjoco,
  title={{DexJoCo}: A benchmark and toolkit for task-oriented dexterous manipulation on {MuJoCo}},
  author={Wang, Hanwen and Zhao, Weizhi and Wang, Xiangyu and Huang, Siyuan and Lin, He and Zheng, Boyuan and Xu, Rongtao and Wang, Gang and Mu, Yao and Wang, He and others},
  journal={arXiv preprint arXiv:2605.16257},
  year={2026}
}

@article{luo2026handson,
  title={{HandsOn}: A Large-Scale Simulation Benchmark for Generalizable Dexterous Manipulation},
  author={Luo, Tianwei and He, Yiming and Wu, Hongjin and Pan, Ting and Ren, Debin and Guo, Haorui and Yang, Junlin and Zuo, Yuxin and Kou, Zhehao and Yang, Kaisen and others},
  journal={arXiv preprint arXiv:2610.26765},
  year={2026}
}

@article{chen2026robodojo,
  title={{RoboDojo}: A unified sim-and-real benchmark for comprehensive evaluation of generalist robot manipulation policies},
  author={Chen, Tianxing and Chen, Yue and Li, Zixuan and Tang, Junyuan and Su, Kailun and Lu, Haoran and Wan, Weijie and Chen, Baijun and Liu, Songling and Yan, Haowen and others},
  journal={arXiv preprint arXiv:2607.04434},
  year={2026}
}

@inproceedings{NEURIPS2023_1d5b9233,
  author={Du, Yilun and Yang, Sherry and Dai, Bo and Dai, Hanjun and Nachum, Ofir and Tenenbaum, Josh and Schuurmans, Dale and Abbeel, Pieter},
  booktitle=NeurIPS,
  title={Learning Universal Policies via Text-Guided Video Generation},
  year={2023}
}

@inproceedings{ICLR2024_2c37c5bc,
  author={Wu, Hongtao and Jing, Ya and Cheang, Chilam and Chen, Guangzeng and Xu, Jiafeng and Li, Xinghang and Liu, Minghuan and Li, Hang and Kong, Tao},
  booktitle=ICLR,
  title={Unleashing Large-Scale Video Generative Pre-training for Visual Robot Manipulation},
  year={2024}
}

@article{zhu2025unified,
  title={{Unified World Models}: Coupling video and action diffusion for pretraining on large robotic datasets},
  author={Zhu, Chuning and Yu, Raymond and Feng, Siyuan and Burchfiel, Benjamin and Shah, Paarth and Gupta, Abhishek},
  journal={arXiv preprint arXiv:2504.02792},
  year={2025}
}

@article{ye2026world,
  title={World action models are zero-shot policies},
  author={Ye, Seonghyeon and Ge, Yunhao and Zheng, Kaiyuan and Gao, Shenyuan and Yu, Sihyun and Kurian, George and Indupuru, Suneel and Tan, You Liang and Zhu, Chuning and Xiang, Jiannan and others},
  journal={arXiv preprint arXiv:2602.15922},
  year={2026}
}

@article{yuan2026fast,
  title={{Fast-WAM}: Do world action models need test-time future imagination?},
  author={Yuan, Tianyuan and Dong, Zibin and Liu, Yicheng and Zhao, Hang},
  journal={arXiv preprint arXiv:2603.16666},
  year={2026}
}

@article{wang2026openwam,
  title={{OpenWAM}: An open, modular exploration towards systematic world-action model pretraining},
  author={Wang, Yuran and Huang, Siqiao and Li, Mingleyang and Zhang, Chenhao and Liang, Jiaqi and Jin, Weiyang and Chen, Yue and Chi, Xuemin and Zhou, Donghao and Yu, Qize and others},
  journal={arXiv preprint arXiv:2609.07398},
  year={2026}
}

@article{liu2026cswam,
  title={{CSWAM}: Better Causal Semantic Representations for Out-of-Distribution Generalization in World Action Models},
  author={Liu, Tianbin and Zhu, Jian and Su, Taiyi and Zhang, Jianjun and Ma, Chong and Huang, Zitai and Lu, Weiyi and Xu, Yi},
  journal={arXiv preprint arXiv:2609.18462},
  year={2026}
}

@inproceedings{o2024open,
  title={{Open X-Embodiment}: Robotic Learning Datasets and {RT-X} Models},
  author={O'Neill, Abby and Rehman, Abdul and Maddukuri, Abhiram and Gupta, Abhishek and Padalkar, Abhishek and Lee, Abraham and Pooley, Acorn and Gupta, Agrim and Mandlekar, Ajay and Jain, Ajinkya and others},
  booktitle=ICRA,
  year={2024}
}

@article{wang2024dexcap,
  title={{DexCap}: Scalable and Portable Mocap Data Collection System for Dexterous Manipulation},
  author={Wang, Chen and Shi, Haochen and Wang, Weizhuo and Zhang, Ruohan and Li, Fei-Fei and Liu, C. Karen},
  journal={arXiv preprint arXiv:2403.07788},
  year={2024}
}

@inproceedings{kareer2025egomimic,
  title={{EgoMimic}: Scaling Imitation Learning via Egocentric Video},
  author={Kareer, Simar and Patel, Dhruv and Punamiya, Ryan and Mathur, Pranay and Cheng, Shuo and Wang, Chen and Hoffman, Judy and Xu, Danfei},
  booktitle=ICRA,
  year={2025}
}

@article{yuan2026qwen,
  title={{Qwen-RobotManip} Technical Report: Alignment Unlocks Scale for Robotic Manipulation Foundation Models},
  author={Yuan, Haoqi and Liang, Zhixuan and Chen, Anzhe and Wang, Ye and Li, Haoyang and Lin, Pei and Huang, Yiyang and Lei, Zixing and Zhang, Tong and Zhang, Jiazhao and others},
  journal={arXiv preprint arXiv:2606.17846},
  year={2026}
}

@article{sun2026ego4wam,
  title={{Ego4WAM}: What Matters When Scaling Egocentric Human Data for Robot Learning?},
  author={Sun, Zhihao and Liu, Liu and Wang, Xinjiang and Jiang, Haoyi and Feng, Wei and Zhang, Huiqiang and Jia, Xiaosong and Su, Zhizhong and Wu, Zuxuan},
  journal={arXiv preprint arXiv:2609.40341},
  year={2026}
}

@inproceedings{wang2024scaling,
  title={Scaling proprioceptive-visual learning with heterogeneous pre-trained transformers},
  author={Wang, Lirui and Chen, Xinlei and Zhao, Jialiang and He, Kaiming},
  booktitle=NeurIPS,
  year={2024}
}

@inproceedings{zheng2026x,
  title={{X-VLA}: Soft-Prompted Transformer as Scalable Cross-Embodiment Vision-Language-Action Model},
  author={Zheng, Jinliang and Li, Jianxiong and Wang, Zhihao and Liu, Dongxiu and Kang, Xirui and Feng, Yuchun and Zheng, Yinan and Zou, Jiayin and Chen, Yilun and Zeng, Jia and others},
  booktitle=ICLR,
  year={2026}
}

@article{doshi2024scaling,
  title={Scaling cross-embodied learning: One policy for manipulation, navigation, locomotion and aviation},
  author={Doshi, Ria and Walke, Homer and Mees, Oier and Dasari, Sudeep and Levine, Sergey},
  journal={arXiv preprint arXiv:2408.11812},
  year={2024}
}

@article{intelligence2025pi_,
  title={{$\pi_{0.5}$}: a Vision-Language-Action Model with Open-World Generalization},
  author={{Physical Intelligence} and Black, Kevin and Brown, Noah and Darpinian, James and Dhabalia, Karan and Driess, Danny and Esmail, Adnan and Equi, Michael and Finn, Chelsea and Fusai, Niccolo and others},
  journal={arXiv preprint arXiv:2504.16054},
  year={2025}
}

@article{wan2025wan,
  title={{Wan}: Open and advanced large-scale video generative models},
  author={Wan, Team and Wang, Ang and Ai, Baole and Wen, Bin and Mao, Chaojie and Xie, Chen-Wei and Chen, Di and Yu, Feiwu and Zhao, Haiming and Yang, Jianxiao and others},
  journal={arXiv preprint arXiv:2503.20314},
  year={2025}
}

@article{zhang2025framepack,
  title={Frame Context Packing and Drift Prevention in Next-Frame-Prediction Video Diffusion Models},
  author={Zhang, Lvmin and Cai, Shengqu and Li, Muyang and Wetzstein, Gordon and Agrawala, Maneesh},
  journal={arXiv preprint arXiv:2504.12626},
  year={2025},
  url={https://arxiv.org/abs/2504.12626}
}

@article{park2026pointwam,
  title={{PointWAM}: {3D} World Action Modeling for Dexterous Robotic Manipulation},
  author={Park, Chunghyun and Kim, Beomjun and Park, Seungcheol and Kwon, Heeseung and Shukla, Yashu and Sim, Seunghoon and Shin, Jinwoo and Cho, Minsu},
  journal={arXiv preprint arXiv:2610.02840},
  year={2026}
}

@article{li2026deco,
  title={{DECO}: Decoupled Multimodal Diffusion Transformer for Bimanual Dexterous Manipulation with a Plugin Tactile Adapter},
  author={Li, Xukun and Sun, Yu and Zhang, Lei and Huang, Bosheng and Peng, Yibo and Meng, Yuan and Jiang, Haojun and Xie, Shaoxuan and Yao, Guocai and Knoll, Alois and others},
  journal={arXiv preprint arXiv:2602.05513},
  year={2026}
}

@article{zhang2026me,
  title={{ME-Dex 1.0}: Bringing heterogeneous tactile sensing into world action modeling},
  author={Zhang, Xuancheng and Liu, Xuetao and Tang, Qianying and Wang, Jizhe and Wang, Runsheng and Cheng, Zhijing and Lin, Bochen and Wen, Haoran and Li, Ming and Zhan, Kun and others},
  journal={arXiv preprint arXiv:2609.21449},
  year={2026}
}

@article{team2024octo,
  title={{Octo}: An open-source generalist robot policy},
  author={{Octo Model Team} and Ghosh, Dibya and Walke, Homer and Pertsch, Karl and Black, Kevin and Mees, Oier and Dasari, Sudeep and Hejna, Joey and Kreiman, Tobias and Xu, Charles and others},
  journal={arXiv preprint arXiv:2405.12213},
  year={2024}
}

@article{kim2024openvla,
  title={{OpenVLA}: An open-source vision-language-action model},
  author={Kim, Moo Jin and Pertsch, Karl and Karamcheti, Siddharth and Xiao, Ted and Balakrishna, Ashwin and Nair, Suraj and Rafailov, Rafael and Foster, Ethan and Lam, Grace and Sanketi, Pannag and others},
  journal={arXiv preprint arXiv:2406.09246},
  year={2024}
}

@article{black2024pi_0,
  title={{$\pi_0$}: A Vision-Language-Action Flow Model for General Robot Control},
  author={Black, Kevin and Brown, Noah and Driess, Danny and Esmail, Adnan and Equi, Michael and Finn, Chelsea and Fusai, Niccolo and Groom, Lachy and Hausman, Karol and Ichter, Brian and others},
  journal={arXiv preprint arXiv:2410.24164},
  year={2024}
}

@article{wang2023mimicplay,
  title={{MimicPlay}: Long-horizon imitation learning by watching human play},
  author={Wang, Chen and Fan, Linxi and Sun, Jiankai and Zhang, Ruohan and Li, Fei-Fei and Xu, Danfei and Zhu, Yuke and Anandkumar, Anima},
  journal={arXiv preprint arXiv:2302.12422},
  year={2023}
}

@article{fu2024humanplus,
  title={{HumanPlus}: Humanoid shadowing and imitation from humans},
  author={Fu, Zipeng and Zhao, Qingqing and Wu, Qi and Wetzstein, Gordon and Finn, Chelsea},
  journal={arXiv preprint arXiv:2406.10454},
  year={2024}
}

@article{bousmalis2023robocat,
  title={{RoboCat}: A self-improving generalist agent for robotic manipulation},
  author={Bousmalis, Konstantinos and Vezzani, Giulia and Rao, Dushyant and Devin, Coline and Lee, Alex X and Bauz{\'a}, Maria and Davchev, Todor and Zhou, Yuxiang and Gupta, Agrim and Raju, Akhil and others},
  journal={arXiv preprint arXiv:2306.11706},
  year={2023}
}

@article{hu2024video,
  title={{Video Prediction Policy}: A generalist robot policy with predictive visual representations},
  author={Hu, Yucheng and Guo, Yanjiang and Wang, Pengchao and Chen, Xiaoyu and Wang, Yen-Jen and Zhang, Jianke and Sreenath, Koushil and Lu, Chaochao and Chen, Jianyu},
  journal={arXiv preprint arXiv:2412.14803},
  year={2024}
}

@article{cheang2024gr,
  title={{GR-2}: A generative video-language-action model with web-scale knowledge for robot manipulation},
  author={Cheang, Chi-Lam and Chen, Guangzeng and Jing, Ya and Kong, Tao and Li, Hang and Li, Yifeng and Liu, Yuxiao and Wu, Hongtao and Xu, Jiafeng and Yang, Yichu and others},
  journal={arXiv preprint arXiv:2410.06158},
  year={2024}
}

@inproceedings{shen2026videovla,
  title={{VideoVLA}: Video generators can be generalizable robot manipulators},
  author={Shen, Yichao and Wei, Fangyun and Du, Zhiying and Liang, Yaobo and Lu, Yan and Yang, Jiaolong and Zheng, Nanning and Guo, Baining},
  booktitle=NeurIPS,
  year={2026}
}

@inproceedings{li2024vision,
  title={Vision-language foundation models as effective robot imitators},
  author={Li, Xinghang and Liu, Minghuan and Zhang, Hanbo and Yu, Cunjun and Xu, Jie and Wu, Hongtao and Cheang, Chilam and Jing, Ya and Zhang, Weinan and Liu, Huaping and others},
  booktitle=ICLR,
  year={2024}
}

@inproceedings{liu2025rdt,
  title={{RDT-1B}: a diffusion foundation model for bimanual manipulation},
  author={Liu, Songming and Wu, Lingxuan and Li, Bangguo and Tan, Hengkai and Chen, Huayu and Wang, Zhengyi and Xu, Ke and Su, Hang and Zhu, Jun},
  booktitle=ICLR,
  year={2025}
}

@article{chi2024universal,
  title={{Universal Manipulation Interface}: In-the-wild robot teaching without in-the-wild robots},
  author={Chi, Cheng and Xu, Zhenjia and Pan, Chuer and Cousineau, Eric and Burchfiel, Benjamin and Feng, Siyuan and Tedrake, Russ and Song, Shuran},
  journal={arXiv preprint arXiv:2402.10329},
  year={2024}
}

@inproceedings{sun2026handworld,
  title={{HandWorld}: Hand-Centric Unified Video Action Generation},
  author={Sun, Zhihao and Du, Zhiying and Yang, Xitong and Wu, Zuxuan},
  booktitle={Proceedings of the IEEE/CVF Conference on Computer Vision and Pattern Recognition},
  year={2026}
}

@article{huang2026mind2actworld,
  title={{Mind2Act World}: A Diagnostic Benchmark for Embodied Mind, Physical Action, and Mind-Action Composition in Robotic Manipulation},
  author={Huang, Yuzhi and Wu, Jie and Huang, Fanding and Lin, Junchao and Zhang, Weichen and Xiong, Ziyi and Li, Yang and Xie, Zhengwei and Wang, Zhimin and Liu, Zhen and Huang, Jiazhen and Zhang, Yuzheng and Liu, Yuche and Yang, Hongyi and Tang, Chen and Tang, Shixiang and Aktas, Hakan and Wu, Adam and Wu, Duo and Ji, Kangye and Xie, Shuzhao and Liu, Huanan and Bu, Weijue and Li, Chenxin and Wang, Xinyuan and Bai, Tianyi and Mao, Yinan and Wang, Jiawei and Li, Minglei and Yu, Heng and Adeli, Ehsan and Li, Minchen and Li, Yong-Lu and {\"O}ztireli, Cengiz and Xu, Huazhe and Yu, Chao and Zhang, Jing and Zhang, Shanghang and Zhou, Weitao and Zhu, Wenwu and Chi, Cheng and Jiang, Jingyan and Wang, Zhi},
  journal={arXiv preprint arXiv:2611.26444},
  year={2026}
}
}

\clearpage
\setcounter{page}{1}
\maketitlesupplementary
\appendix

\section{Action Representation}
\label{sec:supp_motion}

\subsection{Coordinate Frames and Reference Points}
Let $E_k$ be the EEF frame at target time $k$, $W$ the recording frame, and $C_t$ the camera frame at the current observation time $t$. Writing \({}^{A}T_B\) for the transform from $B$ to $A$, we express each pose in an action chunk as
\begin{equation*}
 {}^{C_t}T_{E_k} = ({}^{W}T_{C_t})^{-1}\,{}^{W}T_{E_k}.
\end{equation*}
We hold $C_t$ fixed throughout the chunk. This matters for egocentric video, where expressing each future pose in its own camera frame would mix camera motion with hand motion.

We track the wrist for EgoSuite Alpha, the terminal arm link for ABC130K and RoboDojo Alpha, the attachment site for DexJoCo, and the palm link for HandsOn. We express translation in meters and rotation by the first two columns of the rotation matrix. Each source defines its local tool axes. For example, the DexJoCo attachment site's $x$ axis follows the extended fingers. These conventions specify which physical point moves and how its orientation is measured. Inactive sides and missing targets are masked in the action loss.

\subsection{Action Spaces}
\label{sec:supp_action_spaces}

\vspace{0.05in} \noindent \textbf{Unified 80D action ($U_s$).}
Each source places its available actions in a fixed 80-dimensional layout. A single encoder and decoder operate on that layout across embodiments. The mask selects the entries supervised for a given sample. This design shares parameters by slot.

\vspace{0.05in} \noindent \textbf{Embodiment-specific joints ($J_e$).}
Each embodiment has its own mappings between embodiment-specific control commands and the shared action backbone. The decoder predicts arm joint commands and gripper or finger-joint commands for the target robot. This variant receives no EEF target.

\vspace{0.05in} \noindent \textbf{Embodiment-specific EEF and joints ($(E,J)_e$).}
Both EEF motion and joint controls are available as inputs and targets. Each embodiment uses its own encoder and decoder for the combined representation. Comparing this variant with $J_e$ tests the value of providing task-space motion under the same embodiment-specific parameterization.

\vspace{0.05in} \noindent \textbf{Shared EEF and embodiment-specific joints ($E_s+J_e$).}
A shared encoder maps the EEF pose into the backbone, and an embodiment-specific encoder adds features of its joint controls. Separate heads recover the shared EEF target and the target embodiment's control targets. The same EEF mapping therefore receives supervision across embodiments.

\vspace{0.05in} \noindent \textbf{Shared EEF only ($E_s$).}
EEF motion is the action input and prediction target. A learned embedding takes the place of joint features. A checkpoint trained this way can be adapted with $E_s+J_e$ for joint-space execution or with $E_s$ for task-space execution.

\section{Implementation Details}
\label{sec:supp_implementation}

\subsection{Training Data}
Table~\ref{tab:supp_training_data} gives the sizes of the selected human and real-robot subsets and of the target benchmark datasets. The RoboDojo ablations in Tables~\ref{tab:context_dynamics} and~\ref{tab:anchored_action} use the 2K-hour EgoSuite Alpha subset for human manipulation data. The ABC130K subset contributes about 200 hours of real-robot manipulation. For the main comparisons in Sec.~\ref{sec:cross_embodiment_results}, the cross-embodiment training pool contains about 10,000 hours of human data and only 250 hours of robot data. Video pre-training and action co-training draw on the same recordings. The video objective uses future frames, and the action objective uses the EEF annotations available for each recording during action co-training in the main configuration. Target-robot adaptation retains EEF supervision and adds embodiment-specific control targets.

\begin{table*}[t]
\centering
\caption{Training data by source and subset. Hours count each trajectory once across camera views. HandsOn has 54 source-task labels in its training split and 50 tasks in the Core-50 evaluation. The full EgoSuite collection corresponds to the approximately 10K-hour human-data setting and includes the 2K-hour subset.}
\label{tab:supp_training_data}
\setlength{\tabcolsep}{6pt}
\resizebox{0.6\linewidth}{!}{%
\begin{tabular}{llrrr}
\toprule
\textbf{Dataset or subset} & \textbf{Embodiment} & \textbf{Tasks} & \textbf{Episodes} & \textbf{Hours} \\
\midrule
\multicolumn{5}{@{}l}{\emph{Full human training data}} \\
EgoSuite (full) & Human & 6,044 & 360,238 & $\sim$10,000 \\
\midrule
\multicolumn{5}{@{}l}{\emph{Human and real-robot ablation subsets}} \\
EgoSuite Alpha subset & Human & 500 & 50,992 & 1,999.35 \\
ABC130K subset & Gripper robot & 50 & 7,775 & 199.98 \\
\midrule
\multicolumn{5}{@{}l}{\emph{Target benchmark datasets}} \\
RoboDojo Alpha & ARX X5 grippers & 35 & 3,500 & 20.62 \\
DexJoCo (\emph{rand-obj}) & Allegro hands & 11 & 1,100 & 4.85 \\
HandsOn (train) & Wuji hands & 54 & 15,178 & 47.18 \\
Mind2Act World (train) & ARX X5 grippers & 30 & 4,500 & 75.85 \\
\bottomrule
\end{tabular}%
}
\end{table*}

\subsection{Benchmark Evaluation Protocols}
\vspace{0.05in} \noindent \textbf{RoboDojo.}
The official simulation protocol evaluates 42 tasks with three seeds and 50 trials per task per seed. Each Generalization task splits these trials evenly between standard and randomized layouts~\cite{chen2026robodojo}. We report success rate (SR) and progress score, giving equal weight to Generalization, Precision, Long-Horizon, Memory, and Open in the main comparison. The ablations average the first four categories. The \emph{w/o.\ Memory} columns average Generalization, Precision, and Long-Horizon.

\vspace{0.05in} \noindent \textbf{DexJoCo.}
One policy serves all six single-arm and five bimanual tasks under \emph{rand-obj}~\cite{wang2026dexjoco}. Seeds 0, 1, and 2 each initialize 50 consecutive rollouts per task, for 150 trials per task. We report per-task SR and its unweighted mean. Comparisons with baselines that omit iPad use the same ten tasks for both methods.

\vspace{0.05in} \noindent \textbf{HandsOn.}
On Core-50, trained policies are evaluated once on each of 100 seeds (0-99) per task. The published GPT-6 baseline uses ten trials per task~\cite{luo2026handson}. We report integer SRs for individual tasks and compute the overall and category averages from these rounded task rates.

\vspace{0.05in} \noindent \textbf{Mind2Act World.}
Mind2Act World contains 10 tasks each in Mind, Act, and Mind2Act, each with three difficulty levels. The full official protocol supports Clean and Random scenes~\cite{huang2026mind2actworld}; Table~\ref{tab:mind2act_main} reports only the Clean setting, aggregated across all three levels. The leaderboard baselines use 4,500 official Clean evaluation instances, with 50 trials for each of the 90 task--difficulty combinations. WAX is evaluated on 900 publicly released official Clean validation instances. These results therefore use different evaluation instance sets. We will update the WAX results after the official full-set evaluation. Score measures task completion on a 0--100 scale with partial credit, and SR is the percentage of trials meeting the success condition. Overall Score weights Mind, Act, and Mind2Act by 0.25, 0.25, and 0.50, while Overall SR pools all evaluated Clean trials. The official execution budget is 1.2 times the 90th-percentile demonstration duration for each task and difficulty level.

\begin{table*}[t]
\centering
\caption{Dynamics and action learning on DexJoCo under \emph{rand-obj}. D4, D6, and D8 follow Table~\ref{tab:context_dynamics}, and A1 and A3-A5 follow Table~\ref{tab:anchored_action}. Co-train lists the action co-training representation, with a dash indicating that this stage is skipped. All rows use Joint condition on predicted future features and joint-space execution. Entries report task success rates (\%).}
\label{tab:supp_dexterous_schedule}
\setlength{\tabcolsep}{2pt}
\resizebox{\textwidth}{!}{%
\begin{tabular}{cccll*{12}{c}}
\toprule
\multirow{2}{*}{\textbf{ID}} & \multirow{2}{*}{\textbf{Context}} & \multirow{2}{*}{\textbf{Dynamics}} & \multirow{2}{*}{\textbf{Co-train}} & \multirow{2}{*}{\textbf{Post-train}} & \multicolumn{6}{c}{Single-arm} & \multicolumn{5}{c}{Bimanual} & \multirow{2}{*}{\textbf{Average}} \\
\cmidrule(lr){6-11}\cmidrule(lr){12-16}
 & & & & & Hammer & Mouse & Bucket & Tongs & Glasses & Water & iPad & Hanoi & Assembly & Microwave & Photo & \\
\midrule
D4 & $\checkmark$ & Wan & - & $U_s$ & 71.3 & 46.0 & 88.7 & 33.3 & 44.7 & 80.0 & 33.3 & 0.0 & 6.7 & 62.0 & 66.7 & 48.4 \\
D6 & - & Ours & - & $U_s$ & 73.3 & 36.7 & 66.7 & 71.3 & 77.3 & 76.7 & 52.0 & 16.7 & 0.7 & 72.0 & 79.3 & 56.6 \\
D8 & $\checkmark$ & Ours & - & $U_s$ & 84.0 & 55.3 & 74.7 & 77.3 & 59.3 & 76.0 & 64.7 & 32.0 & 9.3 & 74.7 & 61.3 & 60.8 \\
\midrule
A1 & $\checkmark$ & Ours & $U_s$ & $U_s$ & 87.3 & 68.7 & 82.7 & 84.0 & 55.3 & 84.7 & 67.3 & 16.0 & 8.7 & 82.7 & 61.3 & 63.5 \\
A3 & $\checkmark$ & Ours & $(E,J)_e$ & $(E,J)_e$ & 71.3 & 65.3 & 74.0 & 84.7 & 62.7 & 81.3 & 65.3 & 36.7 & 14.7 & 84.0 & 73.3 & 64.8 \\
A4 & $\checkmark$ & Ours & $E_s+J_e$ & $E_s+J_e$ & 85.3 & 58.7 & 82.7 & 74.0 & 50.0 & 71.3 & 70.7 & 44.7 & 17.3 & 73.3 & 82.0 & 64.5 \\
A5 & $\checkmark$ & Ours & $E_s$ & $E_s+J_e$ & 78.7 & 42.0 & 91.3 & 70.7 & 66.0 & 92.0 & 78.7 & 45.3 & 11.3 & 86.7 & 90.7 & 68.5 \\
\bottomrule
\end{tabular}%
}
\end{table*}

\section{More Experiments}
\label{sec:supp_more_experiments}
\subsection{Dynamics and Action Learning on DexJoCo}

The RoboDojo ablations study grounding dynamics learning in visual context and action learning in shared task-space motion. Table~\ref{tab:supp_dexterous_schedule} extends both questions to DexJoCo, where tasks require finger coordination and bimanual manipulation. We combine selected configurations from Tables~\ref{tab:context_dynamics} and~\ref{tab:anchored_action}. All variants use Joint conditioning on predicted future features and execute joint-space commands. The DexJoCo ablations use the same 2K-hour human subset and accompanying robot data as the RoboDojo ablations whenever a stage uses cross-embodiment data. Row A5 and Ours in Table~\ref{table:dexjoco_rand_obj} follow the same training schedule and use the same robot data; the main result uses the full human dataset (approximately 10K hours).

D4, D6, and D8 use the unified action representation $U_s$ during target post-training and skip action co-training. D8 includes both manipulation-video pre-training and visual context. D4 starts from Wan with visual context, while D6 uses manipulation-video pre-training without visual context. D4 versus D8 tests manipulation-video pre-training, and D6 versus D8 tests visual context under the same action representation and target adaptation procedure.

A1 adds action co-training while retaining $U_s$ during both co-training and post-training. Comparing D8 with A1 tests adding this stage under a fixed representation. Comparing A1 with A5 then tests the staged shared-EEF design against a unified action layout. A3 and A4 provide intermediate controls. Both supervise EEF motion and joints during action co-training and target-robot adaptation, using embodiment-specific and shared EEF mappings, respectively. A3 versus A4 tests sharing the EEF mappings under joint supervision. A4 versus A5 tests introducing joint supervision during adaptation, with the same post-training representation and controller.

We use the same source-data pool for corresponding enabled stages. Evaluation tasks and seeds are fixed across variants, and one policy covers all eleven tasks. Per-task results allow us to examine whether the effects extend across single-arm and bimanual manipulation.

On DexJoCo, manipulation-video pre-training raises average SR from 48.4\% to 60.8\% with visual context enabled (D4 to D8). With video pre-training fixed, adding visual context raises average SR from 56.6\% to 60.8\% (D6 to D8). Sharing EEF mappings while supervising both EEF motion and joints during action co-training and adaptation yields similar average SR (64.8\% for A3 and 64.5\% for A4). Introducing joint supervision during adaptation raises average SR to 68.5\% (A5), extending the benefit of staged shared-motion learning from RoboDojo to dexterous manipulation.

\subsection{Per-Task Results on HandsOn}
\label{sec:handson_full_results}
Table~\ref{tab:handson_full} reports results on all 50 tasks. WAX averages 40.56\% success, compared with 29.06\% for OpenWAM. The task-level differences vary substantially. WAX reaches 92\% on Open Micropipette Box and 91\% on Orient Cup Upright, compared with 36\% and 35\% for OpenWAM. Scoop Marbles remains difficult for both policies (2\% and 0\%, respectively).
\begin{table*}[t]
\centering
\caption{HandsOn Core-50 success rates (\%). Baselines follow HandsOn Table~16, including GPT-6 with \texttt{move\_eef}.}
\label{tab:handson_full}
\footnotesize
\setlength{\tabcolsep}{3pt}
\renewcommand{\arraystretch}{1.0}
\resizebox{\linewidth}{!}{%
\begin{tabular}{@{}rl*{10}{c}@{}}
\toprule
ID & Task & OpenWAM & Fast-WAM & $\pi_{0.5}$ & DM0.5 & LingBot-VLA & HY-Embodied & Motus & Spatial Forcing & GPT-6 & \textbf{WAX} \\
\midrule
01 & Align Blocks in Midair & 2 & 3 & 0 & 0 & 1 & 0 & 0 & 1 & 0 & \textbf{13} \\
02 & Connect Charger and Cable & 1 & 0 & 0 & 0 & 0 & 0 & 0 & 0 & 0 & \textbf{0} \\
03 & Cover Box & 61 & 0 & 34 & 34 & 57 & 38 & 32 & 0 & 0 & \textbf{69} \\
04 & Cover Pitcher & 12 & 3 & 5 & 5 & 5 & 1 & 10 & 0 & 0 & \textbf{36} \\
05 & Fill Cup & 4 & 12 & 6 & 0 & 2 & 0 & 0 & 0 & 0 & \textbf{0} \\
06 & Fit Device Cover & 4 & 3 & 0 & 0 & 2 & 1 & 1 & 1 & 0 & \textbf{13} \\
07 & Flip Sponge & 1 & 0 & 0 & 0 & 0 & 0 & 1 & 0 & 0 & \textbf{0} \\
08 & Hammer Nail & 5 & 0 & 0 & 0 & 1 & 0 & 0 & 1 & 0 & \textbf{10} \\
09 & Insert Peg & 14 & 3 & 2 & 4 & 2 & 1 & 4 & 0 & 0 & \textbf{20} \\
10 & Lift Carton & 14 & 16 & 55 & 53 & 65 & 73 & 8 & 37 & 40 & \textbf{0} \\
\addlinespace[1pt]
11 & Line Up Blocks & 0 & 0 & 0 & 0 & 0 & 0 & 0 & 0 & 0 & \textbf{0} \\
12 & Load and Start Microwave & 47 & 46 & 36 & 4 & 23 & 22 & 8 & 23 & 0 & \textbf{45} \\
13 & Load Cans & 23 & 43 & 17 & 19 & 14 & 13 & 10 & 17 & 0 & \textbf{42} \\
14 & Move and Click Mouse & 44 & 23 & 16 & 38 & 33 & 28 & 13 & 1 & 0 & \textbf{76} \\
15 & Open Drawers & 32 & 36 & 59 & 14 & 62 & 55 & 4 & 19 & 10 & \textbf{85} \\
16 & Open Laptop & 63 & 61 & 42 & 64 & 54 & 54 & 49 & 20 & 0 & \textbf{64} \\
17 & Open Latched Door & 69 & 68 & 63 & 54 & 76 & 73 & 75 & 64 & 0 & \textbf{87} \\
18 & Open Micropipette Box & 36 & 53 & 60 & 43 & 46 & 51 & 8 & 37 & 30 & \textbf{92} \\
19 & Orient Cup Upright & 35 & 26 & 38 & 34 & 36 & 26 & 21 & 8 & 40 & \textbf{91} \\
20 & Pass and Orient Pen & 19 & 8 & 12 & 8 & 9 & 5 & 6 & 3 & 0 & \textbf{21} \\
\addlinespace[1pt]
21 & Pass Block & 33 & 23 & 14 & 13 & 9 & 13 & 10 & 19 & 0 & \textbf{36} \\
22 & Pass Screwdriver & 51 & 79 & 58 & 59 & 52 & 58 & 31 & 64 & 0 & \textbf{79} \\
23 & Photograph Logo & 35 & 27 & 17 & 10 & 19 & 11 & 34 & 10 & 0 & \textbf{51} \\
24 & Place Ball in Bowl & 68 & 76 & 75 & 72 & 22 & 20 & 76 & 16 & 10 & \textbf{86} \\
25 & Place Cup on Plate & 50 & 50 & 62 & 69 & 61 & 55 & 72 & 18 & 30 & \textbf{88} \\
26 & Place Fruit in Bucket & 49 & 38 & 57 & 65 & 13 & 13 & 60 & 10 & 0 & \textbf{93} \\
27 & Place Largest Fitting Ball & 22 & 33 & 35 & 41 & 0 & 3 & 18 & 5 & 0 & \textbf{46} \\
28 & Place Tableware & 18 & 20 & 19 & 25 & 1 & 10 & 13 & 4 & 0 & \textbf{22} \\
29 & Place Wine Glass & 42 & 39 & 22 & 14 & 15 & 15 & 42 & 0 & 0 & \textbf{23} \\
30 & Pour Seasonings & 60 & 34 & 34 & 3 & 37 & 34 & 12 & 5 & 0 & \textbf{61} \\
\addlinespace[1pt]
31 & Prepare Coffee & 16 & 27 & 8 & 2 & 1 & 9 & 11 & 5 & 0 & \textbf{7} \\
32 & Press Soap Pump & 33 & 26 & 9 & 11 & 7 & 0 & 1 & 12 & 0 & \textbf{70} \\
33 & Reposition Marker Grasp & 21 & 22 & 32 & 17 & 15 & 10 & 9 & 3 & 0 & \textbf{44} \\
34 & Roll Ball Through Gate & 26 & 17 & 21 & 30 & 17 & 21 & 15 & 21 & 0 & \textbf{37} \\
35 & Rotate Propeller & 95 & 91 & 82 & 81 & 75 & 76 & 78 & 75 & 70 & \textbf{97} \\
36 & Scoop Marbles & 0 & 0 & 0 & 0 & 0 & 0 & 0 & 0 & 0 & \textbf{2} \\
37 & Scrub Bottle & 18 & 9 & 2 & 9 & 16 & 7 & 0 & 4 & 0 & \textbf{0} \\
38 & Set Dual Knobs & 0 & 1 & 1 & 0 & 1 & 1 & 0 & 1 & 10 & \textbf{4} \\
39 & Set Timer & 0 & 0 & 0 & 0 & 0 & 0 & 0 & 0 & 0 & \textbf{2} \\
40 & Slide Knife Blade & 6 & 14 & 15 & 9 & 2 & 6 & 3 & 6 & 0 & \textbf{23} \\
\addlinespace[1pt]
41 & Sort Nested Cups & 7 & 6 & 2 & 2 & 0 & 2 & 0 & 0 & 0 & \textbf{7} \\
42 & Sort Objects & 70 & 56 & 43 & 21 & 11 & 9 & 33 & 10 & 0 & \textbf{49} \\
43 & Squeeze Scissors & 41 & 34 & 26 & 21 & 12 & 17 & 19 & 20 & 0 & \textbf{50} \\
44 & Stack Blocks & 10 & 2 & 1 & 0 & 0 & 0 & 3 & 0 & 0 & \textbf{16} \\
45 & Stir Pot & 21 & 21 & 4 & 3 & 6 & 1 & 3 & 4 & 0 & \textbf{30} \\
46 & Store Charger & 66 & 74 & 63 & 58 & 45 & 45 & 47 & 36 & 10 & \textbf{91} \\
47 & Trigger Drill on Block & 14 & 6 & 18 & 10 & 28 & 19 & 4 & 5 & 0 & \textbf{55} \\
48 & Unfold Fan & 0 & 3 & 5 & 3 & 2 & 1 & 0 & 0 & 0 & \textbf{5} \\
49 & Unfold Ruler & 57 & 48 & 49 & 26 & 17 & 25 & 33 & 33 & 0 & \textbf{69} \\
50 & Water Plant & 38 & 39 & 24 & 24 & 12 & 25 & 26 & 2 & 10 & \textbf{21} \\
\midrule
& \textbf{Average} & 29.06 & 26.38 & 24.86 & 21.44 & 19.68 & 18.94 & 18.06 & 12.40 & 5.20 & \textbf{40.56} \\
\bottomrule
\end{tabular}%
}
\end{table*}

\section{Visualization}
\label{sec:supp_visualization}
We visualize future video predictions on ABC130K, RoboDojo, DexJoCo, and HandsOn to examine how the video branch represents manipulation across grippers and dexterous hands. Given the task instruction, current observation, and visual context, the model predicts subsequent video frames. The examples here use clips from the training data. The teaser shows predictions on unseen DROID clips (Figure~\ref{figure:teaser}).

\begin{figure*}[p]
\centering
\includegraphics[width=\linewidth,height=0.90\textheight,keepaspectratio]{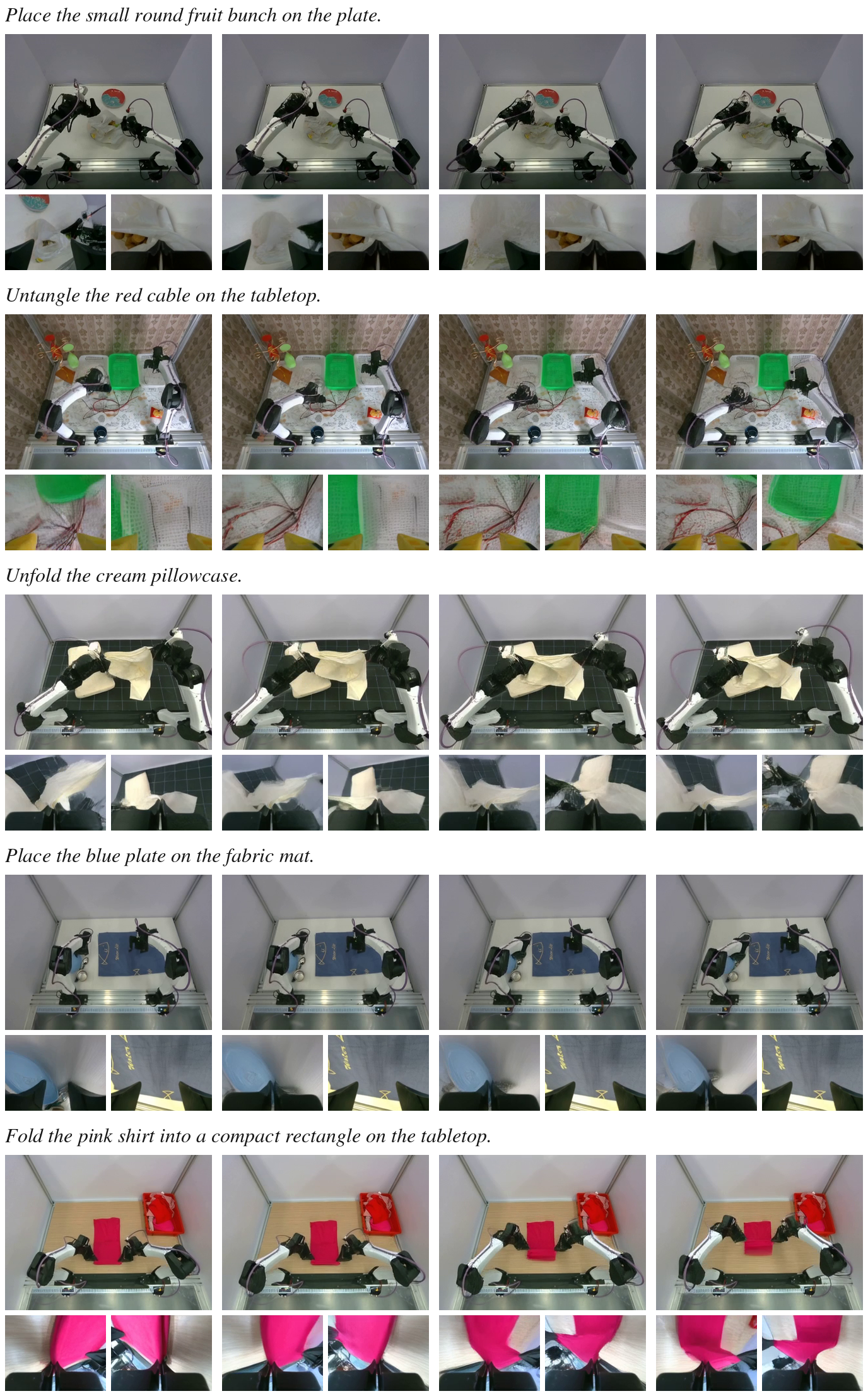}
\caption{\textbf{Video predictions on ABC130K.}}
\label{fig:supp_video_predictions}
\end{figure*}

\begin{figure*}[p]
\centering
\includegraphics[width=\linewidth,height=0.90\textheight,keepaspectratio]{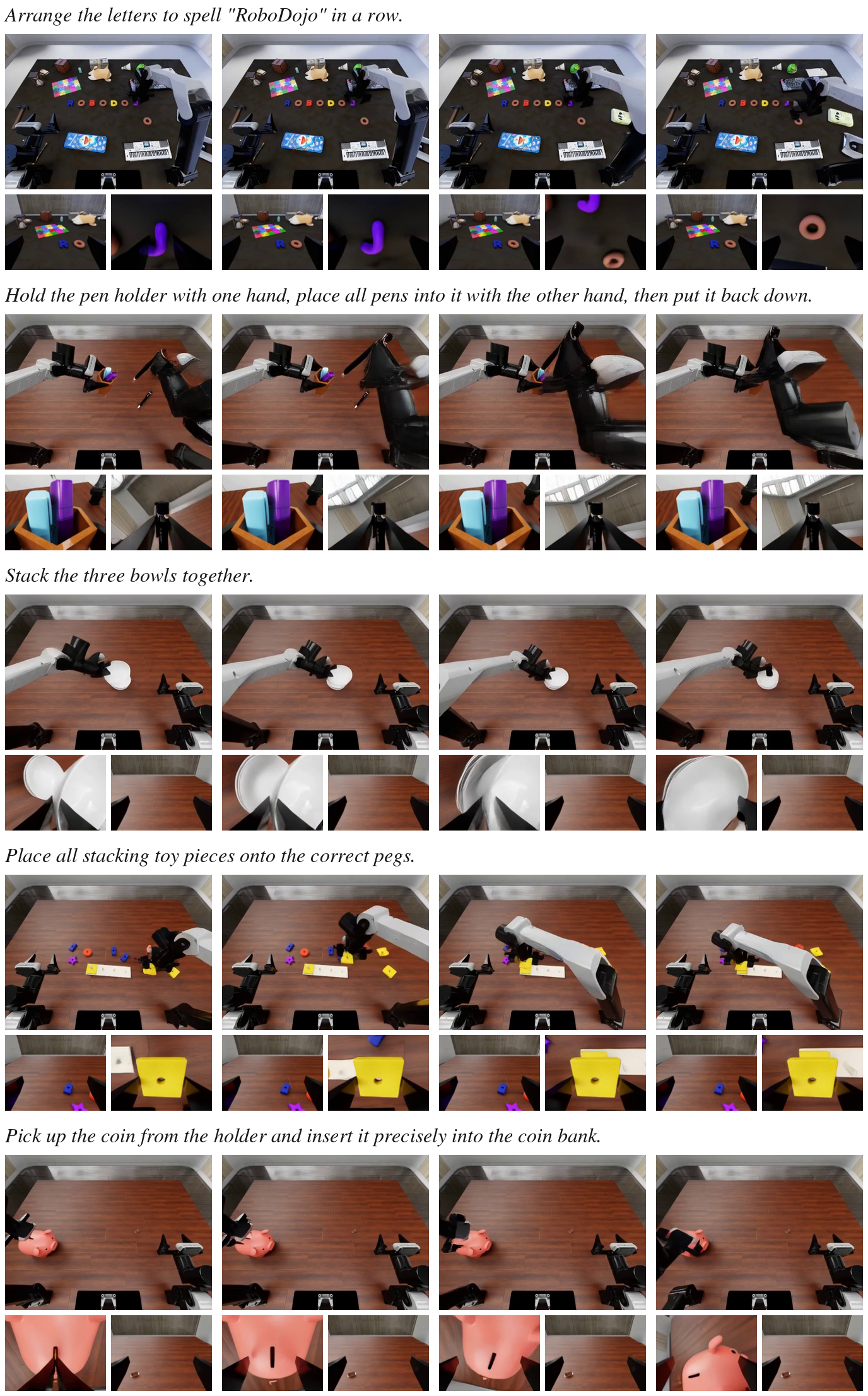}
\caption{\textbf{Video predictions on RoboDojo.}}
\label{fig:supp_video_robodojo}
\end{figure*}

\begin{figure*}[p]
\centering
\includegraphics[width=\linewidth,height=0.90\textheight,keepaspectratio]{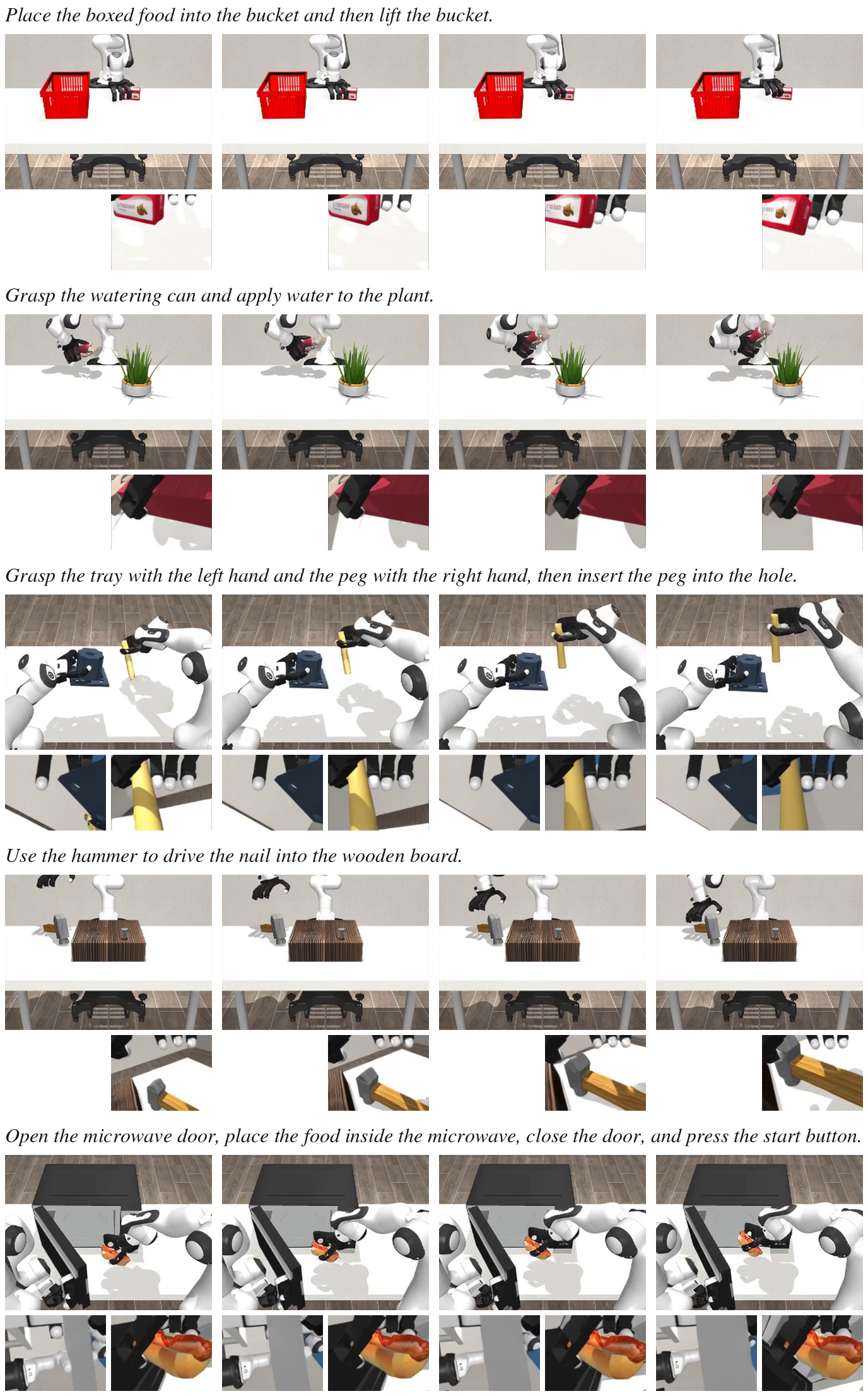}
\caption{\textbf{Video predictions on DexJoCo.} Single-arm tasks have one wrist view, shown in the lower-right panel.}
\label{fig:supp_video_dexjoco}
\end{figure*}

\begin{figure*}[p]
\centering
\includegraphics[width=\linewidth,height=0.90\textheight,keepaspectratio]{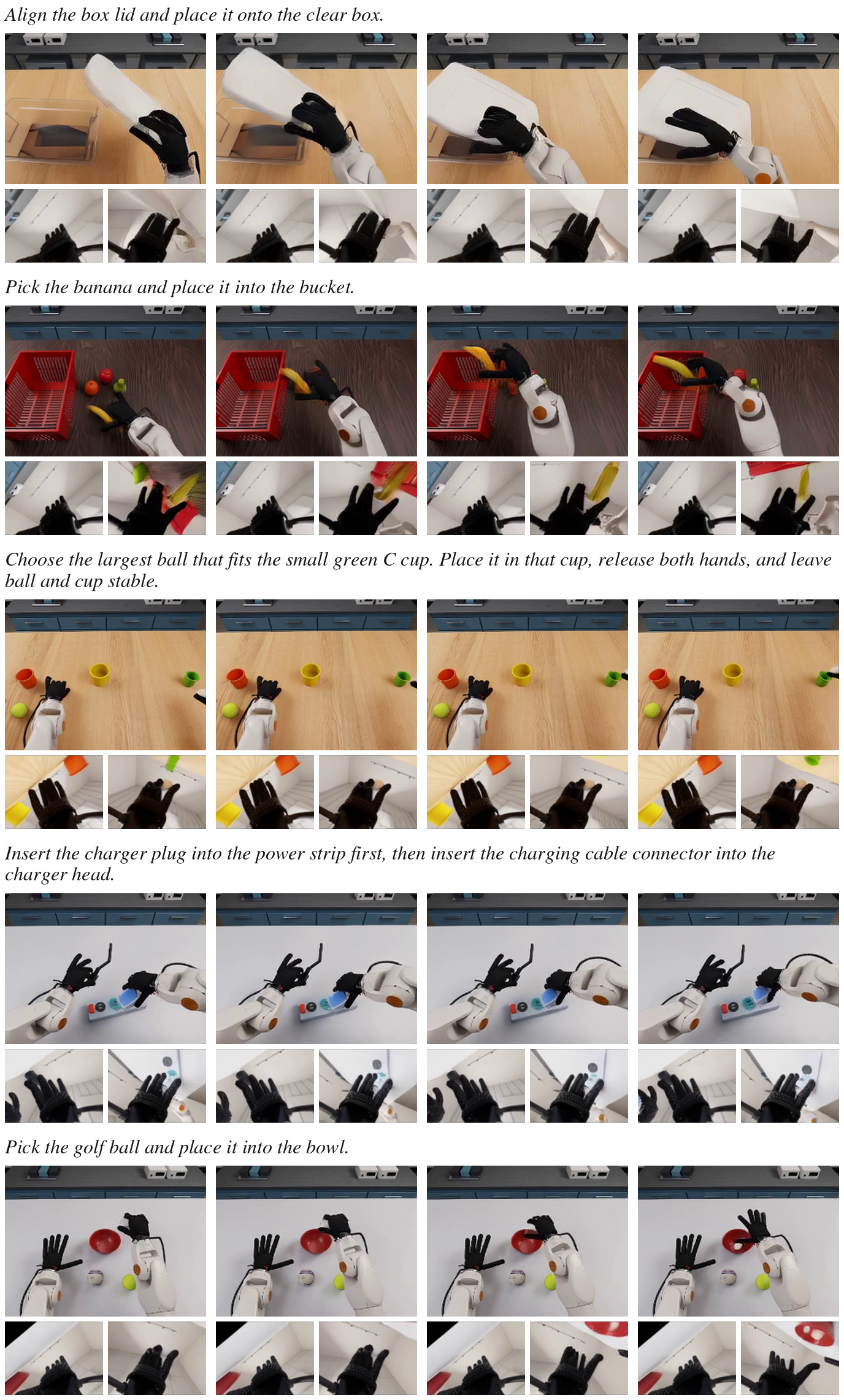}
\caption{\textbf{Video predictions on HandsOn.}}
\label{fig:supp_video_handson}
\end{figure*}

Figures~\ref{fig:supp_video_predictions}-\ref{fig:supp_video_handson} use a common layout. Each row corresponds to one clip, with its instruction above four evenly spaced predicted frames ordered from left to right. Each frame places the main camera view above the available wrist views; single-arm DexJoCo tasks have one wrist view. This layout shows the motion of the end effectors and the resulting changes to the manipulated objects from complementary viewpoints.

\clearpage

\clearpage

\clearpage

\clearpage

\clearpage

\end{document}